\documentclass{article}
\usepackage[preprint]{neurips_2026}
\usepackage[T1]{fontenc}
\usepackage{microtype,graphicx,booktabs,amsmath,amssymb,amsthm,tikz,xcolor}
\usepackage{hyperref}
\definecolor{ink}{HTML}{123249}
\definecolor{slate}{HTML}{475F71}
\definecolor{blueink}{HTML}{165992}
\definecolor{sea}{HTML}{006F63}
\definecolor{rust}{HTML}{B54512}
\definecolor{gridline}{HTML}{C8D6DF}
\definecolor{mist}{HTML}{F1F6FA}

\hypersetup{colorlinks=true,linkcolor=blueink,citecolor=blueink,urlcolor=sea}
\newtheorem{theorem}{Theorem}
\newtheorem{proposition}[theorem]{Proposition}
\newtheorem{lemma}[theorem]{Lemma}
\theoremstyle{definition}
\newtheorem{observation}{Observation}
\newcommand{\ii}{\mathrm{i}}
\newcommand{\V}{\operatorname{Var}}

\newcommand{\dg}{^{\circ}}
\newcommand{\fp}{\mathrm{fp}}
\newcommand{\post}{\mathrm{post}}

\title{Predictable Output Harmonics When\\Key Quantization Breaks RoPE Shift Invariance}

\author{%
  Zhenyu Feng\\
  Saarland University\\
  \texttt{zhfe00001@stud.uni-saarland.de}
}

\begin{document}
\maketitle
\begin{abstract}
Quantization error in language models is usually treated as noise to be made small. We show that part of it is a signal of known form, and use it as a probe. Rotary position embeddings (RoPE) turn each key by an angle that grows with its position, but the quantizer rounds the key on a grid that does not turn. A quarter-turn of a rotary pair only swaps its two axes and flips a sign, so if the grid treats both axes alike, the rounding error repeats every quarter-turn. We prove that only every fourth harmonic of the rotation can then reach the output, whatever the network computes in between. The rule holds for any weights and gives the probe two dials and a switch. The rotation rate sets the frequencies at which the error appears in the output, the start angle sets its phase, and a grid that turns with the keys switches it off. In six language models from 1B to 7B parameters, when we slow one rotary pair, the twelve largest changes in the average 4-bit output spectrum fall exactly on the twelve computed frequencies. The same rules hold for 2-, 4- and 8-bit keys. The fast rotary pairs leave peaks at their own frequencies, and the logits reveal whether the quantizer treats its two axes alike. With one full-precision gradient, the same geometry forecasts, before the quantized model is run, where 4-bit keys change the answer (mean AUC 0.94 on inputs whose answer changes, against 0.51 for the size of the key error). An error that is usually minimized can thus serve as a built-in test signal for how a component acts on the output.
\end{abstract}

\begin{figure*}[t]
\centering
\includegraphics[width=\textwidth]{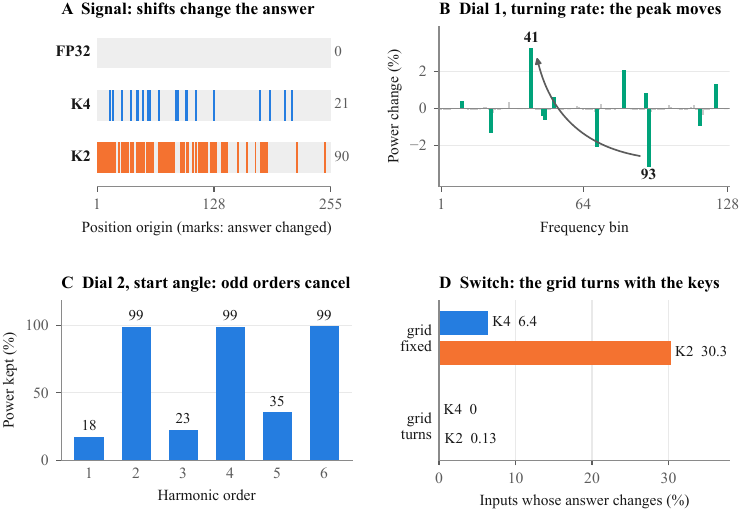}
\caption{\textbf{A probe with two dials and a switch.} \textbf{A.} Llama-3.2-3B reads one input at 255 shifted origins; the origin is the position number of the first token. Marks show where its next token differs from the one at origin 0 in full precision (FP32), with four-bit keys (K4) and with two-bit keys (K2). \textbf{B.} Slowing one key pair moves output power from bin 93 to bin 41, as computed; bin $k$ holds oscillations with $k$ cycles over 256 origins. The twelve largest changes are the twelve predicted bins (green). \textbf{C.} Averaging two start angles $45\dg$ apart cancels most of the odd harmonics of that pair and keeps the even ones. \textbf{D.} Share of inputs whose next token changes with the origin. It drops to 0 (K4) and at most 0.13\% (K2) when the grid turns with the keys. B--D: means over six models, 512 inputs each; B and C at K4 (Section~\ref{sec:validation}).}
\label{fig:teaser}
\end{figure*}

\section{Introduction}

Quantization error is usually something to make small. Caches of keys and values are now stored in eight, four or even two bits, and progress is measured by how little the output suffers \citep{liu2024kivi,hooper2024kvquant}. We look at the same error from the other side. It is made by a device whose geometry we know exactly, a fixed rounding grid. This raises a question:

\begin{center}
\emph{Can quantization error be read as a signal that tells us something\\ about the model it passes through?}
\end{center}

A signal is useful as a probe when its form is known before it enters the system. To learn what a device does, an engineer sends in a tone of known frequency, turns the dials and looks for the tone at the output. We show that rotary position embeddings (RoPE) \citep{su2021roformer}, used by model families such as Llama, Qwen, OLMo and DeepSeek \citep{llama3,qwen3,olmo2,deepseekllm}, turn the rounding error of the keys into such a tone.

RoPE turns queries and keys by angles proportional to their positions, so attention sees only the distance between two tokens. In exact arithmetic it does not matter whether we start counting at 0 or at 15; we call this starting number the \emph{origin}. The rounding grid, however, does not turn with the keys, so the error changes with the origin, and the change reaches the output (Figure~\ref{fig:teaser}A). Llama-3.2-3B reads one passage with a four-bit key cache. Counting from 14, its next token is a period. Counting from 15, it is \emph{to}. Over 255 shifted origins the answer changes at 21 with four-bit keys and at 90 with two-bit keys, and never in full precision.

The tone has a known pitch. Turn a rotary pair by $90\dg$ and its two axes swap, up to a sign. A grid that treats both axes alike looks the same as before, so the rounding error repeats every quarter-turn (Figure~\ref{fig:grid}). As the pair turns, everything the network computes from its rounded keys repeats as well, and a signal with this period contains only every fourth harmonic. The weights decide how strong each harmonic is; the symmetry decides which ones can exist.

This gives the probe two dials and a switch. The first dial is the rate at which a pair turns, which sets the frequencies of its harmonics. When we slow one pair in six trained models, the twelve largest changes in the average four-bit spectrum are exactly the twelve we computed, and the rest of the spectrum stays where it was (Figure~\ref{fig:teaser}B). The second dial is the angle at which the pair starts, which sets the phase: averaging two curves cancels most of the power in every other harmonic (Figure~\ref{fig:teaser}C). The switch is the grid. If it turns with the keys, the error no longer depends on the origin and the signal disappears (Figure~\ref{fig:teaser}D).

Once calibrated, the probe can be read. The fast pairs leave peaks at their own frequencies. A grid that treats its axes differently shows a harmonic that an even-handed grid forbids. In two smaller models, a pure tone sent into the keys comes out with higher harmonics, which the network itself must have made. And weighted by one full-precision gradient, the error tells us, before the quantized model is run, at which origins four-bit keys are most likely to change the answer (Section~\ref{sec:forecast}).

Most regularities known for large language models are empirical, such as scaling laws. This one is derived, for trained models and every input, because it rests on a symmetry of the implementation and not on what the model has learned.

\paragraph{Contributions.}
\makeatletter\@beginparpenalty=10000\makeatother
\begin{itemize}
\setlength{\itemsep}{2pt}
\item \textbf{A law for the error.} We prove which harmonics of a rotary pair can reach the output through any downstream computation: multiples of four when both axes have the same number of bits, multiples of two when they do not. We also give the exact condition under which a change of origin changes an attention row (Section~\ref{sec:theory}, Appendix~\ref{sec:row}).
\item \textbf{A probe with two dials and a switch.} In six models from four families, harmonics appear, move and change phase as computed. Phases at angles not used for fitting are predicted, on average over models, with 0.6--2.2\% of the error of a phase-free model at four bits. The signal disappears when the grid turns with the keys. The same rules hold from two to eight bits (Section~\ref{sec:validation}).
\item \textbf{What the probe reads.} The output shows which rotary pair acts at a given frequency, whether the quantizer treats its two axes alike, and that the network creates harmonics of its own (Sections~\ref{sec:readout} and~\ref{sec:create}).
\item \textbf{A forecast of where the answer changes.} One full-precision gradient per input ranks the origins at which four-bit keys change the answer. On inputs whose answer changes at some origins, the mean AUC, the probability that a changed origin is ranked above an unchanged one, is 0.94, against 0.51 for the size of the key error (Section~\ref{sec:forecast}).
\end{itemize}

\section{What survives a change of origin?}
\label{sec:theory}

\subsection{The intuition in four steps}
\label{sec:intuition}

\begin{figure}[!ht]
\centering
\includegraphics[width=\linewidth]{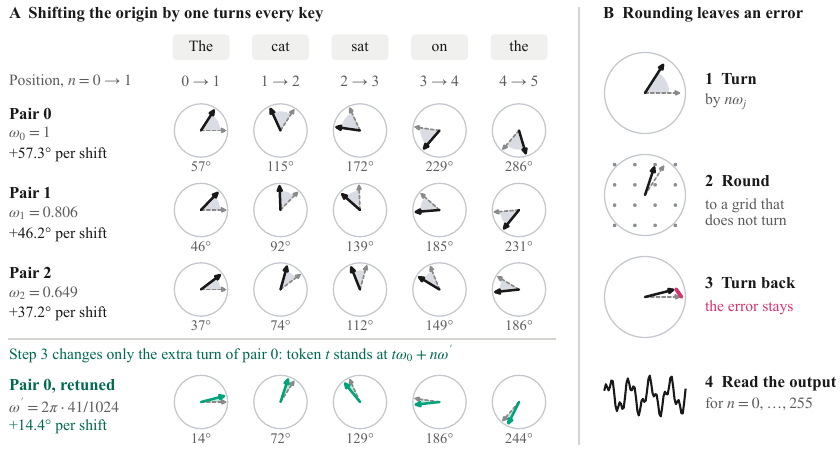}
\caption{\textbf{Step 1: a shift of the origin turns every key, and rounding leaves an error.} \textbf{A.} Angles at origin $n=0$ (dashed) and $n=1$ (solid, printed below) for three of the 64 coordinate pairs of Qwen3-4B, with all keys starting at angle zero. Pair $j$ turns by $\omega_j$ radians per position. Along a row the extra turn (shaded) is the same for every token. In the bottom row pair zero is slowed, and only the extra turn changes: token $t$ stands at $t\omega_0+n\omega'$. \textbf{B.} One pair of one key. Without rounding the two turns cancel. The turn back happens because the query has turned by the same angle.}
\label{fig:turns}
\end{figure}

\begin{figure}[!ht]
\centering
\includegraphics[width=\linewidth]{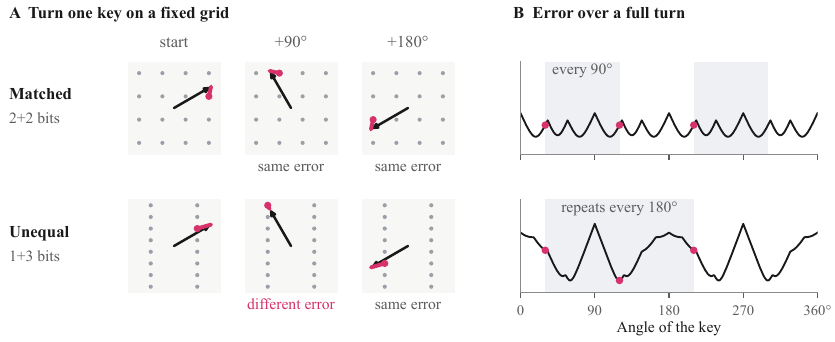}
\caption{\textbf{Step 2: the error repeats as often as the grid does.} \textbf{A.} One key (arrow) is rounded to the nearest grid point (red dot); the red line is the error. With $a{+}b$ bits, one axis has $2^a$ levels and the other $2^b$. After a quarter-turn the matched grid ($a=b$) looks the same, and the error has turned with the key. The unequal grid ($a\ne b$) needs a half-turn. \textbf{B.} Length of the error over a full turn; red dots mark the three angles of panel A and shading marks periods. The symmetry tests use $3{+}3$, $2{+}4$ and $4{+}2$ bits.}
\label{fig:grid}
\end{figure}

\begin{figure}[!ht]
\centering
\includegraphics[width=\linewidth]{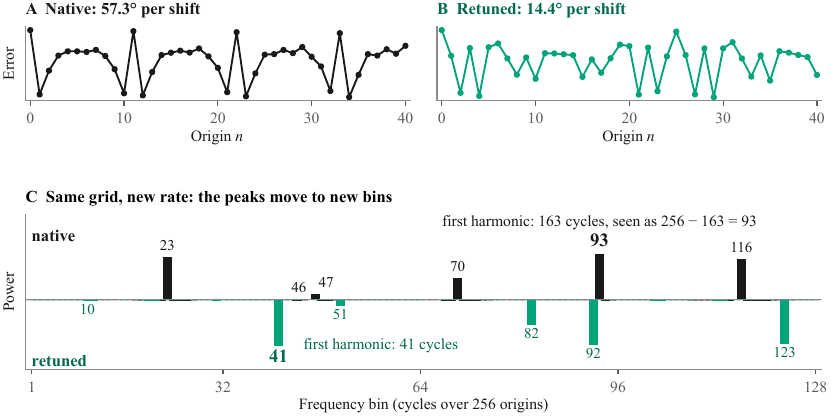}
\caption{\textbf{Step 3: the turning rate decides the bins.} \textbf{A, B.} The error of one key on a $3{+}3$-bit grid as the origin moves, at the native rate of one radian per position and after slowing the pair to $\omega'=2\pi\cdot41/1024$ (first 41 of 256 origins). \textbf{C.} Power spectra of the two curves over all 256 origins; bin $k$ holds oscillations with $k$ cycles; the retuned one is mirrored downward. Labels are the bins of the first six harmonics, computed from the rate alone; peak heights depend on the key. Figure~\ref{fig:spectrum} is the measured counterpart.}
\label{fig:chain}
\end{figure}

\begin{figure}[!ht]
\centering
\includegraphics[width=\linewidth]{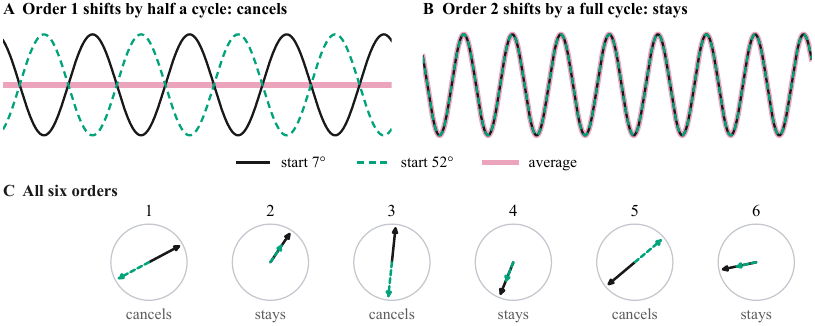}
\caption{\textbf{Step 4: the start angle decides the phase.} \textbf{A, B.} The first and second allowed harmonic (4 and 8 cycles per full turn) along the origins for two start angles $45\dg$ apart, and their average. \textbf{C.} Phase of the first six allowed harmonics at the two start angles; arrow length has no meaning. A start angle $\varphi$ turns harmonic $h$ by $4m_h\varphi$, where $m_h=1,2,3,-4,-5,-6$ is its signed order at the slowed rate (harmonics four to six are folded and turn backwards). Odd harmonics end up opposite and cancel; even ones coincide. Figure~\ref{fig:parity} shows the measured result.}
\label{fig:phase}
\end{figure}

The whole argument fits in four steps, with one figure each (Figures~\ref{fig:turns}--\ref{fig:phase}). The figures are schematic and need only the geometry of one pair of key coordinates. Section~\ref{sec:validation} repeats the steps on trained models. Section~\ref{sec:selection-main} states the rule; derivations are in Appendix~\ref{app:formal}.

\paragraph{Step 1. Shifting the origin turns every key, and rounding leaves an error.}
RoPE rotates each pair of key coordinates by an angle proportional to its position. Shift every position by $n$ and pair $j$ of every key turns by the same extra angle $n\omega_j$ (Figure~\ref{fig:turns}A). The query turns with it, so in exact arithmetic nothing changes. The quantizer, however, rounds the turned pair to a grid that does not turn. This leaves an error that depends on $n$ (Figure~\ref{fig:turns}B).

\paragraph{Step 2. The error repeats as often as the grid does.}
Is this error random? Turn the pair by $90\dg$. Its two coordinates swap, up to a sign. If both axes follow the same rounding rule with the same number of bits, the grid looks exactly as before, so the key is rounded in the same way and the error is the same, only turned (Figure~\ref{fig:grid}, top). If the axes use different numbers of bits, the grid has become its swapped version, and only a half-turn restores it (bottom).

The error therefore repeats every $90\dg$ on a matched grid and every $180\dg$ on an unequal one. A signal that repeats every $90\dg$ contains only harmonics that complete a multiple of four cycles per turn. This is the selection rule. When only this pair turns, everything computed from the rounded keys repeats with them, including the model's logits, so the rule carries over to the output. It depends on the symmetry of the grid and not on how fine the grid is. If the key is quantized \emph{before} the rotation, the grid turns with the pair and the error no longer depends on the angle (Figure~\ref{fig:f-frame}).

\paragraph{Step 3. The turning rate decides the frequency.}
Now move the origin through 256 values. The error oscillates, and how fast depends on how far the pair turns per shift (Figure~\ref{fig:chain}A--B). Take the Fourier transform: bin $k$ collects oscillations that complete $k$ cycles over the 256 origins.

The fastest pair turns by one radian per shift. Its first allowed harmonic turns four times as fast, which makes $4\cdot256/2\pi\approx163$ cycles. Sampling at whole positions folds this to $256-163=93$ (Figure~\ref{fig:f-slide}A), so this harmonic, if present, appears at bin 93. If we slow the pair to $2\pi\cdot41/1024$ radians per shift, the same calculation gives exactly 41 cycles. Its peak then moves from bin 93 to bin 41 (Figure~\ref{fig:chain}C). Higher harmonics follow in the same way. Nothing here was fitted to a model. The rule gives the address of a harmonic, not its strength, so whether a trained model shows these peaks has to be measured (Section~\ref{sec:r2}).

\paragraph{Step 4. The start angle decides the phase.}
Keep the rate and give the pair an extra start angle $\varphi$. A harmonic that turns four times as fast is then shifted by $4\varphi$, the next by $8\varphi$, and so on.

Two start angles that differ by $45\dg$ shift the first harmonic by $180\dg$, so the two curves cancel when averaged (Figure~\ref{fig:phase}A). They shift the second by $360\dg$, so it is kept (Figure~\ref{fig:phase}B). In the ideal case odd harmonics vanish and even ones stay.

\textbf{Summary.} Symmetry decides which harmonics may appear, the rotation rate decides where, and the start angle decides their phase. The weights and the input set the strength of each harmonic, and the network itself can create higher harmonics from a pure first harmonic (Appendix~\ref{sec:mechanism}).

\subsection{The selection rule}
\label{sec:selection-main}

Vary only the encoding angle $\theta$ of one rotary pair and read any output quantity, written $F_{ab}(\theta)$ when the pair's two axes carry $a$ and $b$ bits. A quarter-turn swaps the two axes, so for every downstream computation
\begin{equation}
F_{ab}(\theta+\pi/2)=F_{ba}(\theta)
\label{eq:exchange}
\end{equation}
(derivation in Appendix~\ref{sec:selection}). Nothing about attention, normalization or the remaining layers enters this identity.

\begin{theorem}[Angular orders]
\label{thm:orders}
For bounded, measurable, $2\pi$-periodic responses satisfying
Eq.~\eqref{eq:exchange}, the matched-axis response
$F_{bb}$ has Fourier support in $4\mathbb Z$.

For unequal bit widths, $F_{24}$ and $F_{42}$ have
Fourier support in $2\mathbb Z$. Define their half-sum and
half-difference
\[
S=\tfrac12(F_{24}+F_{42}),\qquad D=\tfrac12(F_{24}-F_{42}).
\]
Then $S$ has Fourier support in $4\mathbb Z$,
while $D$ has Fourier support in $4\mathbb Z+2$.
\end{theorem}

The proof is a single Fourier argument (Appendix~\ref{sec:selection}). Lemma~\ref{lem:minmax} shows that min--max quantized keys followed by any continuous network meet its hypotheses, as long as no key stays at a rounding tie. The theorem is an instance of a
general selection rule. Whenever a scalar response
satisfies
\[
F(\theta+\beta)=\lambda F(\theta),
\]
its nonzero Fourier coefficients must obey
\begin{equation}
\boxed{e^{\ii\ell\beta}=\lambda.}
\label{eq:general-selection}
\end{equation}

In words, a turn by $\beta$ carries order $\ell$ through the angle $\ell\beta$, and an order can be present only if it lands where the response must land. Figure~\ref{fig:f-rule} in Appendix~\ref{sec:selection} draws this check for the quantizers of this work.

For a rotary pair whose angle evolves as
$\theta=\omega n$, these angular orders correspond
to candidate position frequencies $4\omega,8\omega,12\omega,\ldots$ for matched axes and $2\omega,6\omega,10\omega,\ldots$ for the half-difference.

Appendix~\ref{app:formal} also gives the attention-row criterion behind Step~1, the scope of the ideal law, and the finite-sweep statements behind Steps~3 and~4. Averaged over the start angle, power moves to the new bin whenever one harmonic outweighs the others there (Proposition~\ref{prop:migration}); for a single sweep the move is a prediction that we test. When all pairs turn together, the candidate frequencies are $4\sum_j m_j\omega_j$ with integer $m_j$ (Proposition~\ref{prop:joint}). To first order in the key error only the harmonics of single pairs remain, which gives the forecast of Section~\ref{sec:forecast} (Proposition~\ref{prop:first}).

\paragraph{The error as a probe.}
These steps give the error what a probe needs. Its frequencies are known in advance, so it can be recognized at the output. It has two dials, the turning rate and the start angle. And it has a switch: a grid that turns with the keys leaves nothing that depends on the origin.

\paragraph{Four predictions.}
The argument yields four predictions that can be checked on trained models without fitting any frequency or phase to them. Section~\ref{sec:validation} tests each in turn.
\begin{enumerate}
\item \textbf{The origin matters only once keys are quantized (Step 1).} In exact arithmetic the output of the unquantized model does not depend on the origin; with post-RoPE quantized keys it can.
\item \textbf{The grid's symmetry decides which harmonics appear (Step 2).} Matched axes allow only the angular orders $\ell=4,8,12,\ldots$; unequal axes also allow $\ell=2$, and a decoder table with lower symmetry opens $\ell=4$ with the same stored codes.
\item \textbf{Where and in which phase they appear can be computed (Steps 3 and 4).} Slowing one pair moves each harmonic that is present to a bin fixed in advance; a start angle $\varphi$ turns the $m$-th harmonic by $4m\varphi$, so two angles $45\dg$ apart cancel the odd orders.
\item \textbf{A grid that turns with the keys switches the signal off (end of Step 2).} If keys are rounded before the rotation, or in coordinates relative to each group, the error no longer depends on the origin.
\end{enumerate}

\section{Measurements and interventions}
\label{sec:methods}

\paragraph{Models and inputs.}
The models are Llama-3.2-1B and 3B \citep{llama3}, Qwen2.5-Math-1.5B \citep{qwen25math}, Qwen3-4B \citep{qwen3}, OLMo-2-1124-7B \citep{olmo2} and DeepSeek-LLM-7B-Base \citep{deepseekllm}, spanning four families, 1B to 7B parameters, and grouped-query and multi-head attention. Each reads the same 512 inputs: 128 each of synthetic retrieval, WikiText-103 prose \citep{merity2016pointer}, Python code and GSM8K mathematics \citep{cobbe2021verifiers}. The 256 origins of an input form one curve; intervals resample inputs (10,000 bootstrap replicates, pointwise 95\%), separately for each model, domain and width. Appendix~\ref{app:design} gives the full design and the exact form of every check. Table~\ref{tab:models} lists the models.

\paragraph{Two measurements, one readout.}
We use two experiments to separate a real origin change from a controlled change to the quantizer. Within each experiment, the input text, visible token set, and attention mask remain fixed. Unless stated otherwise, the readout $f$ is the target token's logit minus that of the highest scoring \emph{other} token in the uncompressed model at origin zero. We freeze both identities. A fixed difference is a log probability ratio. It can change even when the preferred token stays the same.

\paragraph{Direct renumbering (M2).}
For each $n=0,\ldots,255$ we assign position $t+n$ to token $t$, recompute a 128-token prefix, and read the following 18 tokens with the resulting cache. We score the next token. Only prefix keys are compressed, in groups of 32 consecutive positions per coordinate. Values remain in FP32. We use $b=2$, $4$ or $8$ bits, denoted K2, K4 and K8. Standard post-RoPE compression (\emph{post}) packs the codes and stores an FP16 minimum and step per group.

\paragraph{Controlled rotation (M1).}
We reuse an uncompressed origin-zero prefix. We rotate keys into the desired frame, quantize, then rotate back before reading the suffix. This implements Eq.~\eqref{eq:frame} with FP32 simulated min--max quantization. It lets us change one rate or angle independently. In exact arithmetic with matching codecs, a native-rate sweep reproduces the effect of shifting a RoPE-only model. Finite precision and the precision of group metadata can separate the two paths, so we keep the two measurements distinct and compare them on every input in Appendix~\ref{app:design}. The first three rows of Figure~\ref{fig:turns}A show the turns of M2 and of M1 at the native rate; the bottom row shows M1 with pair zero retuned.

Each prediction becomes one test: H0 for Prediction~1, H1 for 2, H2 for 3 and H3 for 4. Table~\ref{tab:testmap} lists what each test changes, Table~\ref{tab:rules} the rule for passing, and Table~\ref{tab:symbols} the main symbols. The exact constructions, controls and statistics are in Appendix~\ref{app:measure}.

\section{Calibrating the probe: four predictions}
\label{sec:validation}

We test the four predictions in turn. Table~\ref{tab:tests} gives the outcome of every test and Table~\ref{tab:glance} the main numbers for each model. 1{,}411 of 1{,}440 checks passed. Appendix~\ref{app:design} states every rule and Appendix~\ref{app:repro} the settings needed to repeat the tests. Sections~\ref{sec:r0}--\ref{sec:r3} describe four- and two-bit keys, where the signal is strongest, Section~\ref{sec:widths} compares them with eight bits, and Section~\ref{sec:gaps} gives the distance between prediction and measurement on single inputs.

\begin{table}[!t]
\centering
\caption{\textbf{What the four predictions gave.} Six models and 512 inputs each. K8, K4 and K2: eight-, four- and two-bit keys. H1 sets the bits of the two axes of a pair separately: $8{+}8$ and $7{+}9$ under K8, $3{+}3$ and $2{+}4$ in the joint column. Passed: checks met at all widths, over the 24 model--domain groups; Table~\ref{tab:rules} gives the rule of each check. In all tables and figures, $\uparrow$ ($\downarrow$) means that larger (smaller) is better, and ${\to}\,x$ that a value should approach $x$.}
\label{tab:tests}
\footnotesize
\setlength{\tabcolsep}{3.5pt}
\begin{tabular}{@{}cl@{\hspace{5pt}}l@{\hspace{5pt}}cccr@{}}
\toprule
 & Test & What we measure & K8 & K4 & K2 & Passed\\
\midrule
1 & H0 & Inputs whose answer changes with the origin (FP32: 0\%) & 0.4\% & 6.4\% & 30.3\% & 72/72\\
\addlinespace[2pt]
2 & H1a & Curves that must coincide: largest difference & 0.4\% & \multicolumn{2}{c}{1.4\%} & 192/192\\
 &  & The pair that need not coincide: smallest difference & 132\% & \multicolumn{2}{c}{125\%} & \\
 & H1b & Unequal bits: gain in power at $2\omega_0$ & 0.9--4.9$\times$ & \multicolumn{2}{c}{4.6--204$\times$} & 95/96\\
 & H1c & New decoder, same codes: gain in power at $4\omega_2$ & -- & \multicolumn{2}{c}{1.2--19.6$\times$} & 24/24\\
 & H1d & Difference curve a right angle later: matched (${\to}\,1$) & 0.48 & 0.93 & 0.72 & 120/120\\
 &  & \hspace{1em}unequal (${\to}\,{-}1$) & $-0.70$ & \multicolumn{2}{c}{$-0.91$} & \\
\addlinespace[2pt]
3 & H2a & Inputs on which the first harmonic moves to its new bin & 28\% & 79\% & 92\% & 47/72\\
 & H2b & Phase law, mean error by harmonic (no law: 100\%) & 10.6--14.3\% & 0.6--2.2\% & 0.8--16.5\% & 432/432\\
 & H2c & Power kept after averaging two angles: odd (${\to}\,0$) & 78.2\% & 22.5\% & 14.8\% & 72/72\\
 &  & \hspace{1em}even (${\to}\,100\%$) & 99.9\% & 99.5\% & 97.3\% & \\
 & H2d & Groups whose difference curve shifts by 128 origins & 24/24 & 24/24 & 21/24 & 69/72\\
 & H2e & Native curve predicted from the slow one: correlation (${\to}\,1$) & 0.83 & 0.96 & 0.73 & 72/72\\
 & H2f & As H2c, background removed: odd (${\to}\,0$) & 2.1\% & 0.4\% & 0.7\% & 72/72\\
 &  & \hspace{1em}even (${\to}\,100\%$) & 99.4\% & 99.4\% & 96.3\% & \\
\addlinespace[2pt]
4 & H3 & Inputs whose answer changes once the grid turns too & 0\% & 0\% & 0.13\% & 144/144\\
\midrule
 & & All checks & & & & 1411/1440\\
\bottomrule
\end{tabular}
\end{table}

\begin{table}[!t]
\centering
\caption{\textbf{The six models at a glance.} Two numbers separated by a slash are K4 / K2, except for the kept power, which is odd / even at K4. \emph{Answer changes}: inputs whose next token depends on the origin, with a fixed grid and with a grid that turns with the keys (the larger of our two versions). \emph{$2\omega_0$}: gain in power when the axes get $2{+}4$ instead of $3{+}3$ bits. \emph{Moves}: inputs on which the first harmonic leaves its old bin and enters the new one. \emph{Phase error}: largest over six orders, relative to a model without phase. \emph{AUC}: how well the forecast, or the size of the key error, ranks the origins at which K4 changes the answer (50 is chance); its last row covers all 196 such cases. Tables~\ref{tab:models-a} and~\ref{tab:models-b} add the checks.}
\label{tab:glance}
\small\setlength{\tabcolsep}{4pt}
\resizebox{\linewidth}{!}{%
\begin{tabular}{@{}lcccccccc@{}}
\toprule
 & \multicolumn{2}{c}{Answer changes (\%)} & $2\omega_0$ & Moves & Phase error & Power kept (\%) & \multicolumn{2}{c}{AUC (\%)}\\
\cmidrule(lr){2-3}\cmidrule(lr){8-9}
Model & grid fixed & grid turns ${\to}\,0$ & ($\times$) $\uparrow$ & (\%) $\uparrow$ & (\%) $\downarrow$ & odd ${\to}\,0$ / even ${\to}\,100$ & forecast $\uparrow$ & error size\\
\midrule
Llama-3.2-1B & 15.0 / 67.0 & 0 / 0.2 & 101 & 83 / 93 & 1.1 / 28.0 & 14 / 100 & 94 & 52\\
Qwen2.5-Math-1.5B & 6.1 / 31.8 & 0 / 0.2 & 76 & 73 / 90 & 0.5 / 7.6 & 27 / 100 & 94 & 51\\
Llama-3.2-3B & 9.8 / 40.8 & 0 / 0 & 110 & 84 / 95 & 3.3 / 21.2 & 25 / 99 & 95 & 49\\
Qwen3-4B & 1.8 / 9.2 & 0 / 0.4 & 150 & 83 / 94 & 2.8 / 11.4 & 15 / 100 & 95 & 54\\
OLMo-2-7B & 2.0 / 7.8 & 0 / 0 & 63 & 66 / 87 & 4.3 / 18.7 & 38 / 98 & 87 & 62\\
DeepSeek-7B & 3.7 / 25.0 & 0 / 0 & 65 & 86 / 91 & 1.0 / 17.9 & 15 / 100 & 97 & 46\\
\midrule
All & 6.4 / 30.3 & 0 / 0.1 & 94 & 79 / 92 & 2.2 / 16.5 & 22 / 100 & 94 & 51\\
\bottomrule
\end{tabular}}
\end{table}

\subsection{The origin matters only once keys are quantized}
\label{sec:r0}

\begin{observation}\label{obs:origin}
In full precision no input changes its top token at any origin. With post-RoPE keys, 6.4\% of model--input pairs do so at K4 and 30.3\% at K2.
\end{observation}

The largest change of any full-precision logit was $0.0041$, so FP32 arithmetic alone does not account for the effect. Figure~\ref{fig:teaser}A shows one input. This confirms Prediction~1.

\subsection{The grid's symmetry decides which harmonics appear}
\label{sec:r1}

\begin{observation}\label{obs:symmetry}
Curves that symmetry says must coincide differ by at most 1.4\%, and the pair that need not coincide differs by at least 125\%. Breaking the symmetry opens the predicted harmonic.
\end{observation}

\begin{figure}[!ht]
\centering
\includegraphics[width=\linewidth]{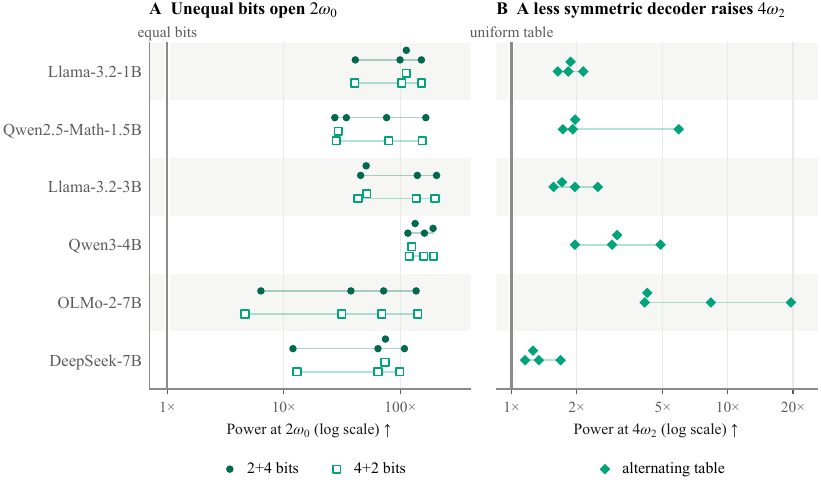}
\caption{\textbf{Breaking the symmetry opens the predicted harmonic.} Each mark is one model and domain; $\omega_j$ is the turning rate of pair $j$. \textbf{A.} Giving the two axes of pair zero different numbers of bits ($2{+}4$ or $4{+}2$) allows the frequency $2\omega_0$: power there, divided by the power of the matched $3{+}3$ grid at native rates (H1b). \textbf{B.} The stored codes stay the same and only the decoding table of pair two changes. The alternating table allows $4\omega_2$ and the uniform one does not (Figure~\ref{fig:geometry}): ratio of their powers there, averaged over the two signs of the decoder (H1c). Other pairs also contribute at $4\omega_2$ under both tables. All 72 ratios exceed one. Marks that would touch are moved off their line; only the horizontal position carries data.}
\label{fig:break}
\end{figure}

The two kinds of comparison are separated by a factor of about 90 or more in every model (Figure~\ref{fig:symmetry}, Appendix~\ref{app:models}). Figure~\ref{fig:break} then breaks the symmetry in two ways.

Unequal bit widths raise the power at $2\omega_0$ by a factor of 4.6 to 204, and do so on at least 94\% of inputs in every group. Keeping the stored codes and changing only the decoding table raises the power at $4\omega_2$ by a factor of 1.2 to 19.6, with a median of 2.0, and does so on 99--100\% of inputs in every model. Other pairs contribute at this frequency under both tables. In the part of the output that depends on the sign choice of the decoder, which removes what the two signs share, the factor is 2.7 to 7{,}472, with a median of about 1{,}000 (Appendix~\ref{sec:h1}). Both tables admit $8\omega_2$, where symmetry predicts no direction (Table~\ref{tab:models-a}). This confirms Prediction~2.

\subsection{The turning rate sets the frequency, and the start angle sets the phase}
\label{sec:r2}

\begin{figure}[!ht]
\centering
\includegraphics[width=\linewidth]{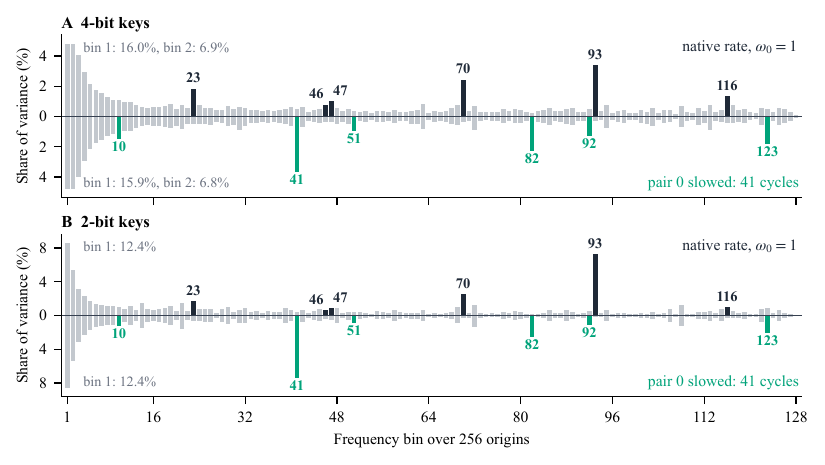}
\caption{\textbf{The complete spectrum: the tracked peaks move and the rest stays.} Every frequency bin of the 256-origin sweep; bin $k$ holds oscillations with $k$ cycles, for $k=1$ to 128 (a real trace has no further independent bins), as a share of the variance over origins; mean over all 3{,}072 model--input pairs. Bars above the axis use native rates ($\omega_0=1$ radian per position). Bars below use pair zero slowed so that its first harmonic completes 41 cycles. Black and green mark the six bins predicted before and after retuning; gray marks all other bins. Printed percentages give the height of bars cut at the axis limit. \textbf{A.} Four-bit keys (K4). \textbf{B.} Two-bit keys (K2).}
\label{fig:spectrum}
\end{figure}

\begin{observation}\label{obs:migration}
Retuning one pair moves power out of the six predicted bins and into the six computed ones. In the pooled K4 spectrum these are the twelve largest changes (Figure~\ref{fig:spectrum}).
\end{observation}

The next four changes, ranks 13 to 16, fall on bins 117, 31, 24 and 72. These are the bins of orders seven and eight, the next two in the series. The rest of the spectrum stays: across the 116 bins outside the two predicted sets, the spectra before and after retuning correlate at $0.999$, and no bin changes by more than $0.33$ points.

The move is visible on single inputs as well. Both changes occurred on the same input in 79\% of cases at order one and 47\% at order six at K4, and in 92\% and 44\% at K2, where chance would give 25\% (Figure~\ref{fig:hits}, Appendix~\ref{app:models}).

\begin{observation}\label{obs:share}
The six predicted bins hold 10.8\% of the origin-dependent variance at K4 and 14.0\% at K2, against 2.3\% in the bins eight places higher.
\end{observation}

The remaining variance comes from the other pairs, higher orders and their interactions (Proposition~\ref{prop:joint}). The harmonics of slowly turning pairs fall in the lowest bins, and the ten lowest hold 39\% (K4) and 31\% (K2). Section~\ref{sec:readout} locates the next six pairs. The controlled and the direct measurements agree on every group (Appendix~\ref{app:design}).

\begin{observation}\label{obs:phase}
With the background and amplitude of each input fitted on 17 angles, the phase law predicts four new angles. On average over models and domains it leaves, depending on the harmonic, 0.6--2.2\% of the error of a phase-free model at K4 and 0.8--16.5\% at K2.
\end{observation}

The two control laws, with reversed rotation or the adjacent order, left about 100\% (Figure~\ref{fig:law}, Appendix~\ref{app:models}).

\begin{observation}\label{obs:cancel}
Averaging two curves $45\dg$ apart removes most odd-order power and keeps the even orders (Figure~\ref{fig:teaser}C).
\end{observation}

Step~4 shows why (Figure~\ref{fig:phase}): over $45\dg$ the odd orders turn by half a cycle and the even orders by whole cycles. Odd orders kept 22.5\% of their power at K4 and 14.8\% at K2, and even orders 99.5\% and 97.3\% (Figure~\ref{fig:parity}, Appendix~\ref{app:models}). A stronger prediction says that the difference curve $f_{52\dg}-f_{45\dg}$ equals $f_{7\dg}-f_{0\dg}$ shifted by 128 origins. Of all 256 shifts, 128 fitted best in 45 of 48 groups; Appendix~\ref{app:models} gives the other three. Together, Observations~\ref{obs:migration}--\ref{obs:cancel} support Prediction~3.

\subsection{A grid that turns with the keys switches the signal off}
\label{sec:r3}

\begin{observation}\label{obs:switch}
When the grid turns with the keys, the signal disappears. Inputs whose top token changes with the origin fall from 6.4\% to 0 at K4 and from 30.3\% to at most 0.13\% at K2, on average over models (Figure~\ref{fig:teaser}D).
\end{observation}

This locates the source of the signal. The bit width and the storage are the same; only the coordinates in which the keys are rounded differ (Figure~\ref{fig:stability}, Appendix~\ref{app:models}). The mean error variance across origins fell from $1.8\times10^{-2}$ to below $3\times10^{-6}$ logit$^2$ at K4 and from $0.29$ to below $6\times10^{-6}$ at K2. The error itself is still there, and agreement with full precision changes much less (Table~\ref{tab:agreement}). What disappears is its dependence on the origin, which is the part we read. This confirms Prediction~4.

\subsection{The same rules from two to eight bits}
\label{sec:widths}

\begin{observation}\label{obs:widths}
With eight-bit keys the error varies over the origins about 140 times less than with four bits, and the answer changes on 0.4\% of inputs. The error still repeats every quarter-turn, follows the phase law and vanishes when the grid turns with the keys.
\end{observation}

Table~\ref{tab:tests} compares the three widths and Table~\ref{tab:k8} gives the eight-bit results by model. Curves that must coincide differ by at most 0.4\%, and the phase law leaves 11--14\% of the error of a phase-free model. The variance falls from $1.3\times10^{-4}$ to below $4\times10^{-7}$ logit$^2$ once the grid turns, and no answer changes any more.

What changes is how easily single peaks can be seen. At eight bits the six predicted bins hold 3.5\% of the origin-dependent variance and the bins eight places higher 2.6\%, so the first harmonics no longer stand out from what the other pairs contribute. Comparing the power of single bins before and after retuning is then inconclusive in all 24 groups (H2a). The contribution of the other pairs can be removed instead. Two sweeps whose start angles differ by $45\dg$ share it, so it cancels in their difference, and what remains depends on the angle of pair zero.

\begin{figure}[!ht]
\centering
\includegraphics[width=\linewidth]{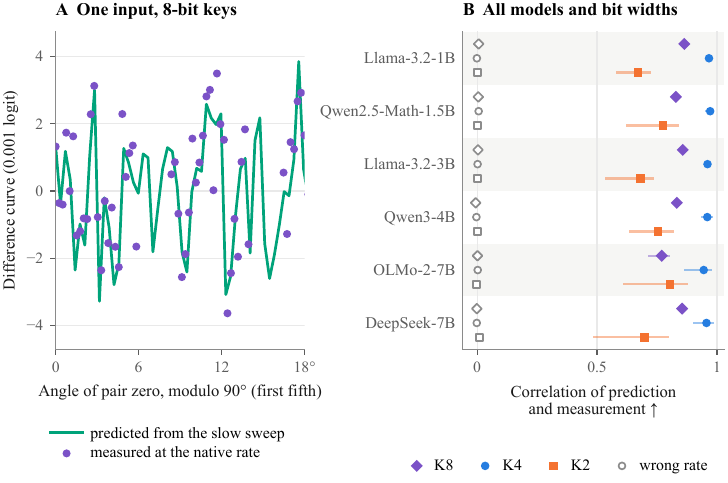}
\caption{\textbf{The same curve at another rate, from two to eight bits.} We subtract two sweeps whose start angles for pair zero differ by $45\dg$, which removes what the other pairs contribute on their own. If the turning rate only decides when each angle is reached, a slow sweep predicts the native one (H2e). \textbf{A.} Difference curve of one Llama-3.2-3B input with eight-bit keys, against the angle of pair zero modulo $90\dg$; the first fifth is shown. Line: slow sweep. Points: native sweep. This input has the median correlation among all 3{,}072. \textbf{B.} Correlation of the predicted and the measured native curve. Marks average the four domains and bars span them. The wrong rate shifts the first harmonic by eight bins. K8, K4 and K2: eight-, four- and two-bit keys.}
\label{fig:widths}
\end{figure}

\begin{observation}\label{obs:transfer}
The difference curve measured at the slow rate predicts the one at the native rate, without fitting. The mean correlation is 0.83 at K8, 0.96 at K4 and 0.73 at K2, and zero when a wrong rate is assumed (Figure~\ref{fig:widths}).
\end{observation}

The turning rate thus decides only when each angle is reached (H2e). Two further tests use the same subtraction. Eleven origins turn pair zero by $630.25\dg$, almost exactly a right angle. After that turn the difference curve repeats, in every group and at every width. The difference between the two sweeps with unequal bits, such as $7{+}9$ and $9{+}7$, changes sign instead, again in every group (H1d). With the background removed, averaging two angles keeps 2.1\%, 0.4\% and 0.7\% of the odd-order power at K8, K4 and K2, and at least 96\% of the even-order power (H2f). The exact constructions are in Appendix~\ref{sec:differences}.

\subsection{How close the predictions are on single inputs}
\label{sec:gaps}

\begin{observation}\label{obs:gaps}
On single inputs the predicted phase misses the measured one by a median of $1.4\dg$ at K4, $5.3\dg$ at K2 and $10.8\dg$ at K8. A random phase would miss by $90\dg$ on average (Figure~\ref{fig:phases}, Appendix~\ref{app:models}).
\end{observation}

\begin{table}[!t]
\centering
\caption{\textbf{How close the predictions are on single inputs.} Median over inputs, with the middle half of the values in brackets; six models and 512 inputs each. \emph{Exact}: the value if prediction and measurement agree completely. A random phase would miss by $90\dg$ on average. H1a is the difference between two curves relative to their variation, H2b the angle by which the prediction misses, H2e a correlation, and H2f and H3 the share of power or variance that is left. H1a covers all three comparisons of each input, with $8{+}8$, $7{+}9$ and $9{+}7$ bits under K8 and $3{+}3$, $2{+}4$ and $4{+}2$ in the joint column. H3 covers both versions of the turning grid.}
\label{tab:gaps}
\footnotesize
\setlength{\tabcolsep}{4.5pt}
\begin{tabular}{@{}llcccc@{}}
\toprule
Test & Prediction & Exact & K8 & K4 & K2\\
\midrule
H1a & Curves that must coincide & 0\% & 0.11\% [0.05, 0.22] & \multicolumn{2}{c}{0.02\% [0.01, 0.03]}\\
 & Pair that need not coincide & -- & 138\% [129, 147] & \multicolumn{2}{c}{143\% [123, 161]}\\
H2b & Phase at a new start angle & $0\dg$ & 10.8$\dg$ [4.6, 22.9] & 1.4$\dg$ [0.6, 3.0] & 5.3$\dg$ [1.9, 13.0]\\
H2e & Native curve from the slow one & 1 & 0.85 [0.81, 0.87] & 0.98 [0.96, 0.99] & 0.78 [0.62, 0.88]\\
H2f & Odd orders after averaging & 0\% & 0.89\% [0.39, 2.12] & 0.04\% [0.01, 0.09] & 0.37\% [0.13, 1.06]\\
 & Even orders after averaging & 100\% & 100.0\% [100.0, 100.0] & 99.9\% [99.8, 100.0] & 98.0\% [94.3, 99.3]\\
H3 & Variance left, turning grid & 0\% & 0.09\% [0.04, 0.19] & $<$0.01\% & $<$0.01\%\\
\bottomrule
\end{tabular}
\end{table}

The checks above ask whether a prediction holds for a group of inputs. Table~\ref{tab:gaps} asks how far it is from the measurement on each input, for the predictions that name a value. Curves that must coincide differ by a median of 0.02\% at an average of three bits per axis and 0.11\% at eight. The pair that need not coincide differs by about 140\% in both cases. The native curve is predicted from the slow one without any fit, with a median correlation of 0.98 at K4. Four bits come closest. At eight bits the signal itself is about 140 times weaker in variance, and at two bits the phase misses grow with the harmonic order.

\section{Reading the probe}
\label{sec:uses}

Section~\ref{sec:validation} shows that the error behaves as computed. We now ask what it tells us about the rotary pairs, the quantizer, the network and the answer.

\subsection{Which pair acts, and on which grid}
\label{sec:readout}

\begin{observation}\label{obs:pairs}
The six pairs after pair zero leave peaks at the frequencies computed from their own rates. At K2 all 36 computed bins, six per model, rise above their surroundings, by a median factor of 6.4. At K4, 35 of 36 do, by a median factor of 2.0. Bins computed from another model's rates do not stand out (1.1).
\end{observation}

\begin{figure}[!ht]
\centering
\includegraphics[width=\linewidth]{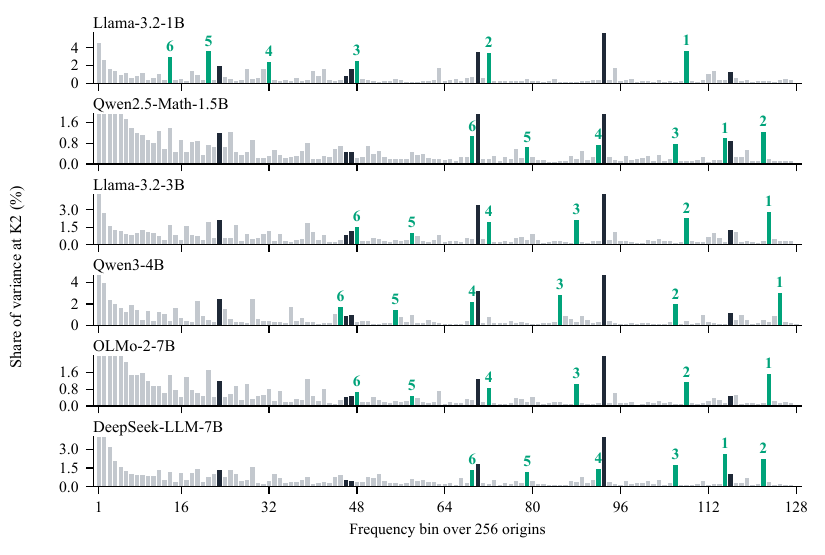}
\caption{\textbf{Every fast pair leaves a peak at its own computed bin.} Native-rate spectra with two-bit keys (K2) for each model, mean over 512 inputs. Green bars, numbered by pair, mark the first harmonics $4\omega_j$ of pairs 1 to 6, where $\omega_j$ is the turning rate of pair $j$, folded onto the 256-origin grid and rounded to the nearest bin; they follow from each model's RoPE frequencies alone. Black marks the six harmonics of pair zero, and gray all other bins. Models with the same frequencies share their bins (Llama-3.2-3B with OLMo-2-7B, Qwen2.5-Math-1.5B with DeepSeek-LLM-7B); tall bars are cut at the axis limit. All 36 computed bins rise above their surroundings, by a median factor of 6.4, while bins computed from the other models' frequencies do not (1.1). With four-bit keys (K4) the factors are 2.0 and 1.1, with 35 of 36 above. Surroundings are the median of the bins within eight, leaving out direct neighbors, the computed bins of the model and bins below 11.}
\label{fig:pairs}
\end{figure}

Pair zero turns at the same rate in every model. The rates of the other pairs depend on the RoPE base and the number of pairs, so models with different rates have different addresses (Figure~\ref{fig:pairs}). A pair can also be singled out by turning its dial. When only pair zero was slowed, its peaks moved and the rest of the spectrum stayed (Figure~\ref{fig:spectrum}).

The output also tells us about the grid. Different numbers of bits on the two axes show at $2\omega_0$, and a new table for the same stored codes shows at $4\omega_2$ (Figure~\ref{fig:break}). In both cases the harmonic that appears is the one that the symmetry of the grid newly allows.

\subsection{The network makes new harmonics}
\label{sec:create}

\begin{figure}[!ht]
\centering
\includegraphics[width=\linewidth]{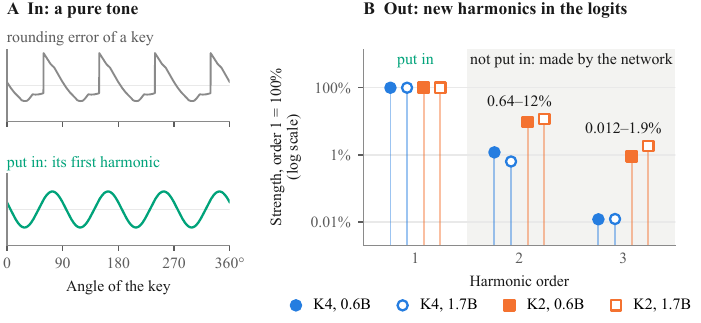}
\caption{\textbf{A pure tone goes in, and new harmonics come out.} \textbf{A.} Rounding makes the error of a key jump as the key turns (top). We add only its first harmonic, a sine with 4 cycles per full turn, to pair zero of the keys (bottom). Schematic curves. \textbf{B.} Measured harmonics in the final logits, as medians relative to order one, for Qwen3-0.6B (filled, 32 inputs) and Qwen3-1.7B (open, 8 inputs). Order $m$ completes $4m$ cycles per turn. K4 and K2: four- and two-bit keys. Printed ranges span the four medians.}
\label{fig:tone}
\end{figure}

The tone can also be sent in alone. On Qwen3-0.6B and 1.7B we put only the first harmonic of pair zero's error into the keys and removed every higher harmonic. The second and third harmonics were still detectable in the final logits in all 80 conditions (Figure~\ref{fig:tone}, Appendix~\ref{sec:mechanism}). They were not in the input, so the network made them. A pure tone thus detects nonlinear computation downstream of the cache.

\subsection{Where four-bit keys change the answer}
\label{sec:forecast}

The selection rule says which frequencies can appear. We now ask whether the same geometry can say in advance at which origins a 4-bit key cache changes the top token. Here an origin counts as changed when the top token differs from that of full precision at the same origin.

The forecast is the first-order effect of the key error on the output. Each rotary pair $j$ contributes a function $A_j$ of its angle: the rounding error of its keys, weighted by the full-precision gradient. A shift by $n$ turns pair $j$ by $n\omega_j$, so
\[
 \hat f(n)=f_0+\sum_jA_j(n\omega_j),
\]
where $f_0$ is the full-precision value (Figure~\ref{fig:f-forecast}, Proposition~\ref{prop:first}). 

By symmetry $A_j$ repeats every quarter-turn. The forecast takes one FP32 forward and backward pass at origin zero and the quantizer's geometry; no gain, offset or phase is fitted. Here $f$ is the gap between the two highest FP32 logits. The lower $\hat f(n)$, the closer the answer is to changing, and we call the lowest origins \emph{sensitive}. All 3{,}072 forecasts were computed and stored before any measurement was read.

\begin{figure}[!ht]
\centering
\includegraphics[width=\linewidth]{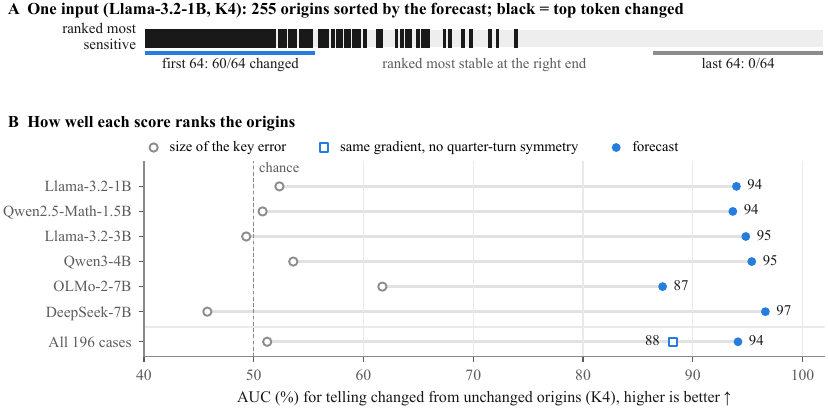}
\caption{\textbf{Sensitive origins can be ranked without running the quantized model.} \textbf{A.} One input: its 255 origins sorted from most to least sensitive by the forecast, black where the top token with four-bit keys (K4) differed from full precision at the same origin. This input was the median by AUC among Llama-3.2-1B inputs with 20--120 changed origins. \textbf{B.} AUC: the probability that a changed origin is ranked as more sensitive than an unchanged one; 50\% is chance. Each row averages over that model's inputs whose answer changes at some origins but not all at K4 (77, 31, 50, 9, 10 and 19 inputs, from top to bottom). The last row averages all 196 such cases and adds a control with the same gradient that ignores the quarter-turn symmetry.}
\label{fig:application}
\end{figure}

\begin{observation}\label{obs:forecast}
Among the 196 of 3{,}072 model--input pairs whose answer changes at some origins but not all, a forecast from one full-precision gradient ranks the changed origins above the others with mean AUC 0.94 at K4. The size of the key error alone gives 0.51 (Figure~\ref{fig:application}). At K2 the two values are 0.76 and 0.50, over 900 such pairs.
\end{observation}

The median AUC is 0.97 at K4, with the middle half of the pairs between 0.94 and 0.99, and 0.81 at K2, between 0.65 and 0.92.

The groups at the two ends of the ranking differ as well. Averaged over all 3{,}072 pairs, the answer changes at 3.26\% of the 64 origins ranked most sensitive and at 0.73\% of the 64 ranked most stable. The difference of 2.53 percentage points [2.07, 3.02] has the same sign in all six models (Table~\ref{tab:forecast}).

The gradient and the symmetry both contribute. The same gradient with a table over the full circle, which ignores the quarter-turn symmetry, reaches AUC 0.88. With the same 128 nodes the symmetry adds 0.059 [0.051, 0.068] at K4 and 0.014 [0.011, 0.017] at K2.

\section{Related work}
\label{sec:related}

Numerical precision is known to interact with rotary embeddings: BF16 arithmetic compromises RoPE's relative-position property \citep{bf16}, rotation phase interacts with the quantization grid \citep{scaling}, and position-dependent rounding error has been traced to persistent key-channel offsets \citep{shah2026local}. Closest to our starting point, \citet{aligned} note that a quarter-turn merely swaps a rotary pair's two channels; we use that exchange to predict angular orders at the output. Key-cache quantizers group keys along time \citep{liu2024kivi}, quantize before RoPE \citep{hooper2024kvquant}, store keys relative to a bucket anchor \citep{dualqk}, or change coordinates with polar codes, commutative codebooks, rotations or learned objectives \citep{wu2025polarquant,li2025commvq,spin,rotate,optr,blockgtq,carrierkv}; these methods make the error smaller or less harmful, while we keep it and read it. The symmetry argument follows group equivariance \citep{cohen} and echoes work on shift invariance in vision \citep{azulay,zhang}. Appendix~\ref{app:related} discusses each line in detail, including spectral views of positional encodings.

\section{Conclusion}

Quantization error is usually minimized. We used it as a signal. The symmetry of the rounding grid fixes which harmonics a rotary pair can send to the output, whatever the downstream computation. The turning rate and the start angle set where and in which phase they arrive, and a grid that turns with the keys switches them off. Six trained models follow these rules with two, four and eight bits. The output then shows which pair acts at a given frequency and how the quantizer treats its two axes. With one full-precision gradient, the same geometry ranks the origins at which a 4-bit cache changes the answer. The signal needs no training and no added component. It is already present when a cache rounds rotated keys on a grid that does not turn with them.

\section*{Use of AI tools}
AI tools were used in preparing this paper, including for its mathematical formulas and figures.

\appendix
\section{Formal statements}
\label{app:formal}

This appendix gives the derivations summarized in Section~\ref{sec:theory}. Table~\ref{tab:symbols} collects the symbols.

\begin{table}[!ht]
\centering
\caption{\textbf{Symbols and names.}}
\label{tab:symbols}
\small
\begin{tabular}{@{}lp{.74\linewidth}@{}}
\toprule
$n$ & Origin: the position number of the first token. A shift by $n$ adds $n$ to every position.\\
pair $j$, $\omega_j$ & The $j$-th pair of key coordinates and its turning rate in radians per position; $\omega_0=1$.\\
$\omega'$ & Slowed rate of pair zero, $2\pi\cdot41/1024$.\\
$\theta$, $\varphi$ & Angle of a pair; extra start angle given to pair zero.\\
$q$, $k_t$ & Query; key at cache position $t$.\\
$a{+}b$ bits & $a$ bits on one axis of a pair and $b$ on the other. Matched axes have $a=b$, unequal axes $a\ne b$.\\
FP32, K8, K4, K2 & Full precision; keys with eight, four and two bits.\\
post, pre, block & Keys rounded after the rotation (the grid is fixed), before it (the grid turns with each key), or relative to the start of their group of 32 (the grid turns with the block).\\
angular order $\ell$ & A component with $\ell$ cycles per full turn of a pair.\\
harmonic order $m$ & The $m$-th allowed harmonic of a matched pair, $\ell=4m$. Negative $m$ turn the other way.\\
$h$, $m_h$ & The six harmonics $h=1,\ldots,6$ that we track; the signed order read at their bins at the slowed rate, $m_h=1,2,3,-4,-5,-6$.\\
bin $k$, $H_k$ & A component with $k$ cycles over the $N=256$ origins; its complex coefficient.\\
$p$, $p'$ & Cycles of the first harmonic of pair zero over the 256 origins: $p\approx163$ at the native rate, seen at bin 93, and $p'=41$ at the slowed rate.\\
$f$, $\hat f$ & Readout, the difference between two logits; its first-order forecast.\\
$A_j$ & Table of pair $j$ in the forecast: its rounding error at each angle, weighted by the gradient.\\
M1, M2 & Controlled rotation inside the quantizer; direct renumbering of all positions.\\
H0--H3 & The tests of Predictions 1--4.\\
\bottomrule
\end{tabular}
\end{table}

\subsection{Formal statement: an attention row}
\label{sec:row}

Write $R_n$ for a block rotation with angles $n\omega_j$ in rotary pairs $j$. Consider a head of dimension $d_{\mathrm{head}}$ and fix the content vectors entering it. Let $q$ and $K=(k_t)_t$ include their original position rotations. Write $Q$ for encoding followed by reconstruction. The shifted query is $R_nq$. Expressing the shifted keys in the query's original frame gives
\begin{equation}
 C_n=R_{-n}Q(R_nK),\qquad d_t(n)=(C_n-C_0)_t .
 \label{eq:frame}
\end{equation}
Here rotations act on every vector in a group. Set $d_t=0$ on uncompressed keys.

\begin{figure}[!ht]
\centering
\includegraphics[width=\linewidth]{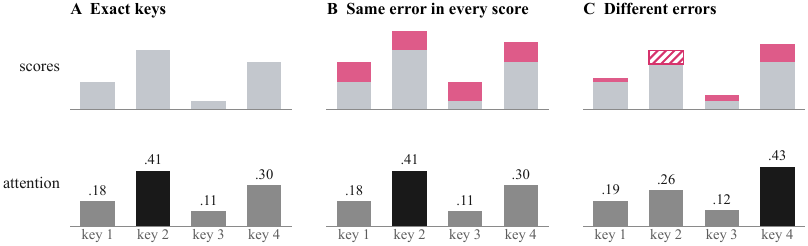}
\caption{\textbf{When a quantized key matters (Proposition~\ref{prop:row}).} \textbf{A.} Scores of four keys (query times key, before the softmax) and their attention weights. \textbf{B.} If quantization adds the same amount to every score, the weights do not change. \textbf{C.} If the amounts differ (red; hatched where a score falls), the weights change, and here a different key receives the most attention. The proposition applies the same criterion to two origins. Schematic.}
\label{fig:f-row}
\end{figure}

\begin{proposition}[Row criterion]\label{prop:row}
With a fixed visible set and fixed score biases, the softmax row at origin $n$ equals the row at origin zero if and only if $q^\top d_t(n)$ is constant across visible keys.
\end{proposition}
\begin{proof}
For any visible keys $t,u$, the attention weights $\alpha_t(n)$ satisfy
\[
 \log\frac{\alpha_t(n)}{\alpha_u(n)}-\log\frac{\alpha_t(0)}{\alpha_u(0)}
 =\frac{q^\top(d_t(n)-d_u(n))}{\sqrt{d_{\mathrm{head}}}}.
\]
The ratios determine the normalized row.
\end{proof}
In words, an error that raises every score by the same amount is invisible; only differences between keys count (Figure~\ref{fig:f-row}).

Commuting with the shift, $Q(R_nK)=R_n Q(K)$, suffices but is not necessary: the criterion only asks that $q^\top d_t(n)$ be constant across visible keys. A change to a key can also be invisible to this particular query. Even a changed row can be hidden by identical values. Appendix~\ref{app:counter} constructs a one-step example where the change reaches the output.

\subsection{Formal statement: the selection rule}
\label{sec:selection}

We now make Steps 1 and 2 precise for a single rotary
pair. We fix all other rotations and vary only the
encoding angle $\theta$ of the selected pair.

\paragraph{Rotation and quantization.}
Write $R_\theta$ for the two-dimensional rotation by $\theta$. A quarter-turn exchanges the two coordinates and
negates one of them:
\[
J = R_{\pi/2},
\qquad
J\binom{x}{y}=\binom{-y}{x}.
\]

Let $x$ and $y$ denote the grouped values along the
two axes of a rotary pair. We define a quantizer with
$a$ and $b$ bits assigned to the respective axes as
\begin{equation}
Q_{ab}\binom{x}{y}
=
\binom{q_a(x)}{q_b(y)},
\end{equation}
where $q_b$ denotes scalar quantization followed by
reconstruction at $b$ bits.

We assume identical grouping, the same quantizer
family on both axes, and reflection symmetry,
\begin{equation}
q_b(-v)=-q_b(v),
\end{equation}
for every bit width under consideration.
Here $q_b$ acts on the whole vector of grouped values along one axis, since min--max range and step depend on the group; reflection symmetry is required of this group map, not of a scalar rounding rule. The quantizer is separable across coordinates: the two axes of a pair are encoded independently. The intervention applies the same angle $\theta$ to the selected pair in every layer and key head.

Applying a quarter-turn before quantization gives
\begin{align}
Q_{ab}J\binom{x}{y}
&= Q_{ab}\binom{-y}{x} \nonumber\\
&= \binom{-q_a(y)}{q_b(x)} \nonumber\\
&= JQ_{ba}\binom{x}{y}.
\end{align}
We therefore obtain the exchange identity
\begin{equation}
\boxed{Q_{ab}J=JQ_{ba}.}
\label{eq:quantizer-exchange}
\end{equation}

\begin{figure}[!ht]
\centering
\includegraphics[width=\linewidth]{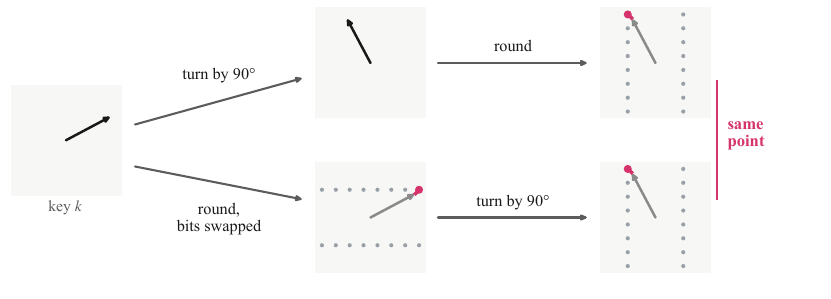}
\caption{\textbf{The exchange identity.} Turning a key by $90\dg$ and then rounding it (top) ends at the same point as rounding it with the two bit widths swapped and then turning it (bottom). If both axes use the same number of bits, the swap changes nothing, so turning and rounding commute. Gray dots are the rounding grid and the red dot is the rounded key. Schematic with 1 and 3 bits.}
\label{fig:f-exchange}
\end{figure}

Geometrically, a quarter-turn preserves a matched
quantization grid and exchanges the two unequal
grids (Figure~\ref{fig:grid}). Figure~\ref{fig:f-exchange} shows both sides of Eq.~\eqref{eq:quantizer-exchange}.

\paragraph{From quantized keys to model outputs.}
To isolate the effect of quantization, we rotate the
keys before encoding and rotate them back after
reconstruction. The resulting operator is
\[
T_{ab}(\theta)
=R_{-\theta}Q_{ab}R_\theta.
\]

Using Eq.~\eqref{eq:quantizer-exchange}, we obtain
\[
T_{ab}(\theta+\pi/2)
=R_{-\theta}J^{-1}Q_{ab}JR_\theta
=R_{-\theta}Q_{ba}R_\theta
=T_{ba}(\theta).
\]

Let $F_{ab}(\theta)$ denote any scalar model
readout downstream of this intervention, including
an attention score, a final logit, or a logit
difference.

Whenever the identity holds at every affected cache
read, the two interventions produce identical
reconstructed keys. Equal inputs to each subsequent
operation yield equal hidden states by induction.
This is Eq.~\eqref{eq:exchange}.

This identity requires no linearity assumption on
the downstream network. In particular, nonlinear
attention and feed-forward layers can change the
strength of individual harmonics while preserving
the symmetry of the response.

\paragraph{The hypotheses hold for min--max quantized keys.}
Reflection symmetry needs care at rounding ties, and Theorem~\ref{thm:orders} asks for bounded measurable responses. The next lemma covers both points.

\begin{lemma}[Min--max quantizers qualify]\label{lem:minmax}
Let $q_b$ be the min--max quantizer with $L_b=2^b-1$ steps and nearest-level rounding, applied to a fixed group of key pairs $k_1,\ldots,k_T\in\mathbb R^2$ rotated by $\theta$.
(a) If no unrounded index of a group $v$ is a half-integer, then $q_b(-v)=-q_b(v)$.
(b) Suppose that no $k_i$ equals $(1-\mu)k_j+\mu k_l$ with $k_j\ne k_l$ and $\mu=(r+\tfrac12)/L_b$ for an integer $0\le r<L_b$. Then half-integer indices occur at only finitely many angles per turn.
(c) Under the condition of (b) for both widths $a$ and $b$, if the rest of the network is a continuous function of the reconstructed keys, $F_{ab}$ is bounded and continuous except at finitely many angles per turn.
\end{lemma}
\begin{proof}
Part (a) is shown in Appendix~\ref{app:grid}. For (b), treat equal keys as one. If all keys are equal the group is reconstructed exactly. Otherwise consider the first axis; the second is the same with $\theta$ shifted by a quarter-turn. Two distinct keys have equal first coordinates at two angles per turn, so the turn splits into finitely many arcs on which the same key $k_j$ attains the minimum and the same key $k_l\neq k_j$ the maximum. On such an arc the index of $k_i$ is $r+\tfrac12$ exactly when the first coordinate of $R_\theta w$ vanishes, where $w=k_i-(1-\mu)k_j-\mu k_l$. By assumption $w\ne0$, so this happens at most twice per turn. There are finitely many arcs, keys and values of $r$. For (c), between the exceptional angles all codes and the identities of the extreme keys are constant, so the reconstruction is continuous in $\theta$. It never leaves the range of the group. The reconstructed keys therefore stay in a compact set, on which a continuous network is bounded.
\end{proof}

In both of our measurements the prefix is computed before its keys are compressed, so in exact arithmetic every group is fixed up to rotation throughout a sweep, as the lemma requires. Condition (b) excludes keys that lie exactly on special points between two others, such as the middle one of $(0,0)$, $(1,0)$, $(2,0)$, which stays at a rounding tie at every angle. We assume the condition for every affected group; Observation~\ref{obs:symmetry} gives the measured deviation. Where it holds, Eqs.~\eqref{eq:quantizer-exchange} and~\eqref{eq:exchange} hold for all but finitely many angles, which leaves every Fourier coefficient unchanged. On a finite set of sampled angles, ties must also be absent at the sampled angles themselves.

\begin{figure}[!ht]
\centering
\includegraphics[width=\linewidth]{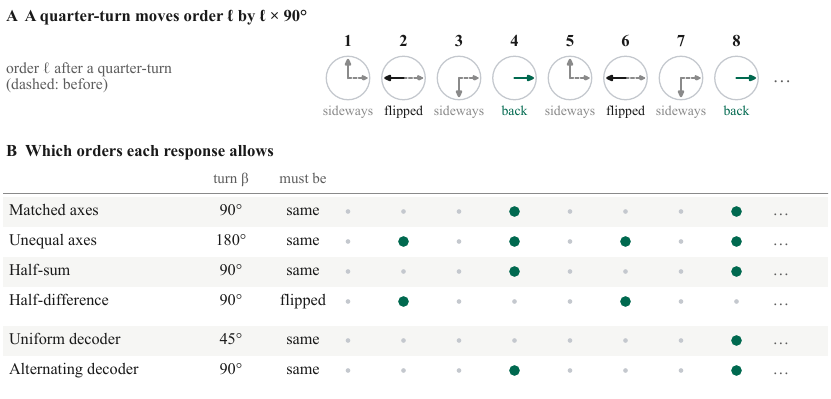}
\caption{\textbf{The selection rule as a picture.} Order $\ell$ completes $\ell$ cycles per full turn. \textbf{A.} A quarter-turn carries order $\ell$ through $\ell$ quarter-turns. Orders 4 and 8 come back to where they started, orders 2 and 6 end up opposite, and odd orders point sideways. \textbf{B.} If a response must be the same after a turn by $\beta$ ($\lambda=+1$), only the orders that come back survive; if it must be flipped ($\lambda=-1$), only the opposite ones do. Large dots mark the allowed positive orders up to eight; the pattern repeats beyond. Matched axes have equal bits, unequal axes $2{+}4$ or $4{+}2$; the half-sum and half-difference combine those two responses. The two decoders read the same stored codes (Appendix~\ref{sec:h1}).}
\label{fig:f-rule}
\end{figure}

\paragraph{General rule.}
Let $F$ be $2\pi$-periodic and integrable with $F(\theta+\beta)=\lambda F(\theta)$ for almost every $\theta$. Replacing $\theta$ by $\theta+\beta$ in the integral for its Fourier coefficient $c_\ell$ gives $\lambda c_\ell=e^{\ii\ell\beta}c_\ell$. Hence $c_\ell=0$ unless $e^{\ii\ell\beta}=\lambda$, which is Eq.~\eqref{eq:general-selection}. Figure~\ref{fig:f-rule} shows it as a picture.

\paragraph{Proof of Theorem~\ref{thm:orders}.}
Set $a=b$ in Eq.~\eqref{eq:exchange}: $F_{bb}$ satisfies the general rule with $\beta=\pi/2$ and $\lambda=1$. Its orders obey $e^{\ii\ell\pi/2}=1$, hence $\ell\in4\mathbb Z$.

For unequal widths, Eq.~\eqref{eq:exchange} reads $F_{24}(\theta+\pi/2)=F_{42}(\theta)$ and $F_{42}(\theta+\pi/2)=F_{24}(\theta)$. Applying both in turn gives period $\pi$ for each, hence $\ell\in2\mathbb Z$. Adding them gives $S(\theta+\pi/2)=S(\theta)$, hence $\ell\in4\mathbb Z$. Subtracting them gives $D(\theta+\pi/2)=-D(\theta)$, so $\lambda=-1$, $e^{\ii\ell\pi/2}=-1$ and $\ell\in4\mathbb Z+2$. \hfill$\square$

\paragraph{Mathematical background.}
The argument uses standard tools. Exact rotary attention is invariant under the continuous rotation group $\mathrm{SO}(2)$, while a matched quantizer keeps only its four-element subgroup $C_4$, generated by $J$; Eq.~\eqref{eq:quantizer-exchange} is an equivariance statement in the sense of group-equivariant networks \citep{cohen}. Decomposing the response into the characters of $C_4$ gives the rule $e^{\ii\ell\beta}=\lambda$, the same argument that yields selection rules for spectral lines in physics. Folding, leakage and the window identity of Appendix~\ref{sec:window} are standard discrete Fourier analysis, and the phase and cancellation laws follow from the complex coefficients. What is new is the object: we apply this reasoning to trained language models and test whether a prediction derived from the cache alone survives every downstream layer to the final logits.

\paragraph{Scope of the ideal law.}
The symmetry involves more than equal bit widths: the coordinate rules, grouping, and
reconstruction procedure must respect the
corresponding transformations.

For adaptive min--max quantization, reflection
reverses the integer grid. At exact half-step ties,
the rounding convention matters. Finite precision
can also break the identity (Appendix~\ref{app:grid}).
The identities therefore hold in exact arithmetic away from ties. The simulated FP32 codec approximates them: curves that must coincide differed by at most 1.4\% on the six models (Observation~\ref{obs:symmetry}). Stored low-precision metadata, such as an FP16 step recomputed from rounded end points, can perturb them further. We treat both as measured residuals.

\paragraph{Sampled angles.}
Experiments evaluate $F$ on $M$ equally spaced angles $\theta_j=2\pi j/M$. If $4\mid M$, a quarter-turn maps the grid onto itself, so Eq.~\eqref{eq:exchange} holds sample by sample when no sampled angle is exceptional in the sense of Lemma~\ref{lem:minmax}, and the discrete Fourier coefficients obey the same selection rules as Theorem~\ref{thm:orders}, with orders read modulo $M$.

\subsection{Formal statement: a finite position sweep}
\label{sec:window}

This subsection makes Steps 3 and 4 precise. For matched axes let $G_n(\theta)$ be the response with all other pairs at their settings for origin $n$. Write $c_m[n]$ for its angular coefficient at order $4m$. Scan $N$ origins with selected rate $\omega$ and extra angle $\varphi$. Define
\begin{align}
 f_\varphi(n)&=G_n(\omega n+\varphi),\nonumber\\
 H_k(\varphi)&=\frac1N\sum_{n=0}^{N-1}f_\varphi(n)e^{-2\pi\ii kn/N}.
\end{align}
Put $p=4\omega N/(2\pi)$. Taking the angular Fourier coefficient of this finite sum gives the exact identity
\begin{equation}
 [H_k]_{4m}=\frac1N\sum_{n=0}^{N-1}c_m[n]\,
       e^{-2\pi\ii(k-mp)n/N}.
 \label{eq:window}
\end{equation}
Indeed, substituting $\theta=\omega n+\varphi$ in each integral produces the factor $e^{4\ii m\omega n}$. The argument needs no pointwise convergence at quantization thresholds.
The identity is exact for the angularly resolved
component of each frequency bin. It does not imply
that the full spectral coefficient follows a single
phase law when multiple angular orders contribute
to the same bin.

Write $\hat c_m(\kappa)=N^{-1}\sum_{n=0}^{N-1}c_m[n]e^{-2\pi\ii\kappa n/N}$ for real $\kappa$. It is fixed by the other pairs at each origin and does not depend on the selected rate $\omega$.

\begin{proposition}[Migration]\label{prop:migration}
(a) $[H_k]_{4m}=\hat c_m(k-mp)$: changing $\omega$ only translates each angular order along the frequency axis.
(b) Let $\bar P_k$ average $|H_k(\varphi)|^2$ over $\varphi$ uniform on $[0,\pi/2)$, or, if $H_k$ is a trigonometric polynomial whose orders $m$ are distinct modulo $L$, over $L$ equally spaced values in that interval. Then $\bar P_k=\sum_m|\hat c_m(k-mp)|^2$, with no cross terms between orders.
(c) Let $M_0\ge1$ and $\tau=N^{-1}\sum_n\sum_{|r|>M_0}|c_r[n]|^2$, and change the rate from $p$ to $p'$. If some order $1\le|m|\le M_0$ satisfies
\begin{equation}
 |\hat c_m(k-mp)|^2>\sum_{1\le|r|\le M_0}|\hat c_r(k-rp')|^2+\tau,
 \label{eq:migration}
\end{equation}
the averaged power at bin $k$ falls. If some order satisfies the same inequality at a bin $k'$ with $p$ and $p'$ exchanged, the averaged power at $k'$ rises.
\end{proposition}
\begin{proof}
(a) is Eq.~\eqref{eq:window}. For (b), $H_k(\varphi)=\sum_m[H_k]_{4m}e^{4\ii m\varphi}$ and the modes are orthogonal under the stated averages. For (c), the order-zero term $|\hat c_0(k)|^2$ in (b) does not depend on the rate and cancels from the change in $\bar P_k$. The remaining terms sum to at least $|\hat c_m(k-mp)|^2$ before the change. After it, the orders up to $M_0$ give the sum in Eq.~\eqref{eq:migration}. By the Cauchy--Schwarz inequality $|\hat c_r(\kappa)|^2\le N^{-1}\sum_n|c_r[n]|^2$, so the orders above $M_0$ give at most $\tau$. The statement for $k'$ follows by exchanging $p$ and $p'$.
\end{proof}
\begin{figure}[!ht]
\centering
\includegraphics[width=\linewidth]{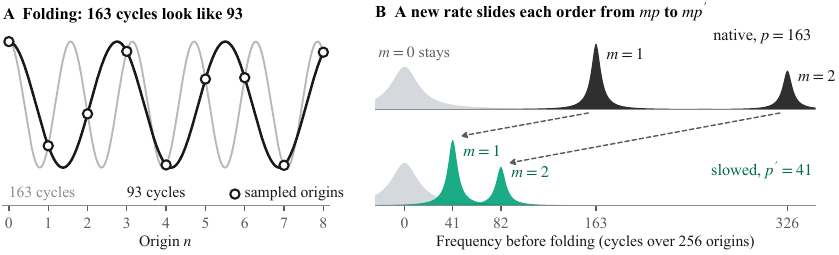}
\caption{\textbf{Two facts behind the bins.} \textbf{A.} Folding: at whole-numbered origins a wave of 163 cycles per 256 origins takes the same values as one of $256-163=93$ cycles, so its power is read at bin 93. \textbf{B.} Proposition~\ref{prop:migration}(a): harmonic order $m$ keeps its shape and moves from $mp$ to $mp'$ when the rate changes, where $p$ and $p'$ are the cycles of the first harmonic over 256 origins. Order zero, the background from the other pairs, stays in place. Schematic; negative orders are omitted.}
\label{fig:f-slide}
\end{figure}

Figure~\ref{fig:f-slide}B shows part (a). The condition in part (c) says that what one order brings to a bin outweighs everything that the other nonzero orders bring there at the other rate. It assumes nothing about order zero, which contains everything the other pairs contribute on their own. Suppose first that the coefficients do not depend on the origin. The new rate $p'=41$ is an integer, so at that rate an order reaches a bin only if its center lies exactly on it, and the condition at a source bin $k$ reduces to $|\hat c_m(k-mp)|^2>\tau$ for $M_0\le20$. At a target bin the native orders leak in, with a power that falls off as the inverse square of the distance to their centers. At the two rates of Section~\ref{sec:h2} each of the twelve bins has one order within $1/2$, and no other order up to $|r|=11$ comes that close; the first collision is order $-12$ of the native rate at bin 92. Modulation by other pairs broadens every contribution, so for a real model the condition has to be checked on data. The tail $\tau$ vanishes as $M_0$ grows, by Parseval's identity, but a rounded signal has jumps and its orders never stop exactly.

\paragraph{A check on the measured records.}
The 17 start angles measured at the slowed rate give $c_m[n]$ for $|m|\le8$, up to aliasing modulo 17. By part (a) the same coefficients describe the native rate. We tested this on the separately measured native sweep: after subtracting order zero, the orders of pair zero predicted what remained with a median explained variance $\mathrm{EV}$ of $0.64$ at K4 and $0.82$ at K2 (Appendix~\ref{app:numerics}), against $-0.98$ and $-0.99$ at a wrong rate. With $M_0=8$ and $\tau$ left out, Eq.~\eqref{eq:migration} held at both bins on 94--99\% of model--input pairs at K4 and 83--99\% at K2, depending on the harmonic. The averaged power computed from these coefficients moved in both predicted directions on 94--100\% and 89--99\% of pairs. This supports the migration of averaged power in trained models.

Part (c) concerns $\varphi$-averaged power. A single-$\varphi$ spectrum keeps cross terms of the form in Eq.~\eqref{eq:interference}, and the migration tests in Section~\ref{sec:h2} measure this case, with one angle. It treats the two bins separately because they can belong to different signed orders. For the first harmonic, $m=1$ moves from bin 163 to 41 and its conjugate $m=-1$ from 93 to 215. In the one-sided spectrum of a real signal both read $93\to41$.

\begin{proposition}[All pairs turning]\label{prop:joint}
Let every rotary pair $j$ have matched axes and angle $\theta_j=\omega_jn+\varphi_j$, and let $G(\boldsymbol\theta)$ be the response, bounded and measurable. Its Fourier coefficients vanish except at orders $4\mathbf m$ with $\mathbf m$ an integer vector; call these $\gamma_{\mathbf m}$. With $p_j=4\omega_jN/(2\pi)$ and $W(\kappa)=N^{-1}\sum_{n=0}^{N-1}e^{-2\pi\ii\kappa n/N}$, the coefficient of $H_k$ at order $4\mathbf m$ in the start angles is $\gamma_{\mathbf m}W(k-\mathbf m\cdot\mathbf p)$, and the power averaged over start angles that are independent and uniform is $\sum_{\mathbf m}|\gamma_{\mathbf m}|^2\,|W(k-\mathbf m\cdot\mathbf p)|^2$.
\end{proposition}
\begin{proof}
The quantizer encodes each coordinate separately, so Eq.~\eqref{eq:quantizer-exchange} applies to one pair while the others are held fixed. Hence $G$ has period $\pi/2$ in each angle and the general rule applies angle by angle. The remaining claims follow as in Eq.~\eqref{eq:window} and Proposition~\ref{prop:migration}(b), with constant coefficients $\gamma_{\mathbf m}$.
\end{proof}
A change of origin turns all pairs at once. Its candidate frequencies are therefore $4\sum_jm_j\omega_j$: the harmonics of each pair and their sums and differences. The six bins that we track belong to one pair. The combinations are among the places where the rest of the variance can lie (Observation~\ref{obs:share}).

If $c_m[n]$ is constant, the right side of Eq.~\eqref{eq:window} is a finite geometric sum centered at $mp$. An integer center gives a single bin modulo $N$. A fractional center leaks into neighboring bins. Dependence on the other pairs can broaden or displace either pattern. For a real trace, frequencies above Nyquist appear conjugated in the one-sided spectrum.

Thus symmetry specifies candidate frequencies and a phase law. Peak heights and ranks depend on the model, and the sign of a power change also depends on the background. Adding $\delta$ to a complex coefficient $Z$ gives
\begin{equation}
 \Delta P=|\delta|^2+2\operatorname{Re}(\overline Z\delta).
 \label{eq:interference}
\end{equation}
The directional and phase predictions below test how well a single component survives these effects.

\subsection{Formal statement: the forecast}
\label{sec:first}

Let $f$ be the readout as a function of all prefix keys, with the suffix held fixed. Let $k_{t,j}\in\mathbb R^2$ be pair $j$ of the unquantized key at cache position $t$ at origin zero, where $t$ also runs over layers and heads. Write $f_0$ for the value of $f$ at these keys and $g_{t,j}$ for its gradient there. Pair $j$ contributes the angular function
\begin{equation}
 A_j(\theta)=\sum_t g_{t,j}^\top\bigl[R_{-\theta}\,Q(R_\theta k_{\cdot,j})-k_{\cdot,j}\bigr]_t .
 \label{eq:pair-table}
\end{equation}
The forecast adds these functions at the angles that a shift by $n$ produces:
\begin{equation}
 \hat f(n)=f_0+\sum_jA_j(n\omega_j).
 \label{eq:forecast}
\end{equation}

\begin{figure}[!ht]
\centering
\includegraphics[width=\linewidth]{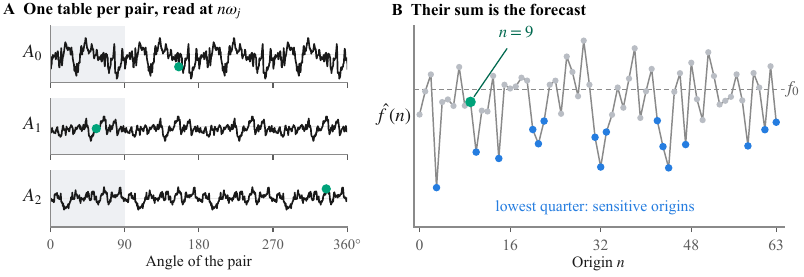}
\caption{\textbf{How the forecast is computed.} \textbf{A.} For each rotary pair $j$, one table $A_j$ gives the gradient-weighted rounding error at every angle. It repeats every quarter-turn, so the shaded part is enough. A shift by $n$ turns pair $j$ by $n\omega_j$ and reads the table at that angle (green, $n=9$). \textbf{B.} The sum of the readings, added to the full-precision value $f_0$, is $\hat f(n)$. The lowest values mark the sensitive origins. Schematic with random keys and three pairs; the models have 32 to 64.}
\label{fig:f-forecast}
\end{figure}

\begin{proposition}[First-order forecast]\label{prop:first}
Let $e(n)$ be the reconstruction error of all prefix keys at origin $n$ in the query's frame. If $f$ is twice continuously differentiable and its Hessian has operator norm at most $\Lambda$ on the segment from the unquantized to the reconstructed keys, then
\[
 |f(n)-\hat f(n)|\le\tfrac12\Lambda\,\|e(n)\|^2 .
\]
With matched axes each $A_j$ has orders in $4\mathbb Z$ only. The forecast therefore contains the frequencies $4m\omega_j$ of single pairs and no combination of several pairs.
\end{proposition}
\begin{proof}
The prefix is computed before compression, so $f(n)$ is $f$ evaluated at the unquantized keys plus $e(n)$. The quantizer encodes pairs separately, so $e(n)$ splits into one part per pair, and the inner product of $e(n)$ with the gradient is exactly $\sum_jA_j(n\omega_j)$. Taylor's theorem bounds the rest. Eq.~\eqref{eq:quantizer-exchange} gives $A_j(\theta+\pi/2)=A_j(\theta)$, and the general rule applies.
\end{proof}
Figure~\ref{fig:f-forecast} shows the computation.

Two consequences follow. The forecast needs one gradient and one table per pair on $[0,\pi/2)$, because $A_j$ repeats every quarter-turn. And sums and differences of the pair frequencies (Proposition~\ref{prop:joint}) can enter only through the second-order remainder. The bound scales with the squared key error, which is consistent with the sharper forecast at K4 (Table~\ref{tab:forecast}).

The program evaluates each $A_j$ at 128 angles and interpolates. With the interpolant $\tilde A_j$ in place of $A_j$, the bound gains the term $\sum_j|A_j(n\omega_j)-\tilde A_j(n\omega_j)|$. The proposition concerns the gap between two fixed tokens; Section~\ref{sec:forecast} tests the ranking for the top token itself.

\paragraph{What is proved and what is tested.}
Proved in exact arithmetic: the row criterion, the allowed orders, the location and phase of each angular order, the migration of start-angle-averaged power under the conditions of Proposition~\ref{prop:migration}, the first-order form of the forecast and the order of its error (Proposition~\ref{prop:first}), and the invariance of the two alternative frames (Proposition~\ref{prop:frame}). Measured in Section~\ref{sec:validation}: the size of each harmonic, the direction of a power change in a single sweep, the phase of the whole coefficient in a bin, and the shift between difference curves, for which a separable response is sufficient. Measured in Section~\ref{sec:forecast}: how well the first-order forecast ranks origins.

\section{Measurement details}
\label{app:measure}

This appendix gives the constructions summarized in Table~\ref{tab:testmap}.

\begin{table}[t]
\centering
\caption{\textbf{What each test changes and what it predicts.} M1 and M2 are the two measurements of Section~\ref{sec:methods}.}
\label{tab:testmap}
\small
\begin{tabular}{@{}lp{.42\linewidth}p{.46\linewidth}@{}}
\toprule
Test & What we change & Prediction \\
\midrule
H0 & Position origin $n=0\ldots255$ (M2) & Quantized readouts vary across origins far more than FP32 \\
H1 & Bit split of pair~0: $3{+}3$, $2{+}4$, $4{+}2$, and $8{+}8$, $7{+}9$, $9{+}7$ (M1) & Matched axes repeat every $90\dg$, unequal axes only every $180\dg$; unequal axes add power at $2\omega_0$ \\
 & Decoder table of pair~2, same codes (M2) & The alternating table adds power at $4\omega_2$ \\
H2 & Rate of pair~0 to $2\pi\cdot41/1024$ (M1) & Harmonics move from bins $93,70,23,116,47,46$ to $41,82,123,92,51,10$ \\
 & Start angle $\varphi$ of pair~0 (M1) & Phase turns by $4m\varphi$; at $45\dg$ apart odd orders cancel; the difference curve shifts by 128 origins; the slow curve predicts the native one \\
H3 & Quantize before RoPE (pre) or in group-relative coordinates (block) (M2) & The origin dependence vanishes \\
\bottomrule
\end{tabular}
\end{table}

\subsection{H1. Changing the quantizer symmetry}
\label{sec:h1}

\paragraph{Exchanging the axes.}
We first rotate pair zero alone through 128 equally spaced angles over one turn. We compare a $3+3$-bit grid to itself at a quarter-turn, a $2+4$ grid to itself at a half-turn, and $2+4$ to $4+2$ at a quarter-turn. Equation~\eqref{eq:exchange} predicts agreement in all three cases. Comparing $2+4$ to itself at a quarter-turn tests whether breaking the symmetry produces a detectable effect. The theorem permits a difference; the test measures it.

Restoring the native rates makes the newly allowed angular order two observable through the projection at $2\omega_0$. With $\omega_0=1$, its center lies at bin $81.49$ for $N=256$. We project at the exact frequency to avoid choosing between bins 81 and 82. A change of bit allocation also changes distortion, motivating a tighter control.

\begin{figure}[t]
\centering
\begin{tikzpicture}[x=1cm,y=1cm,font=\rmfamily\footnotesize,text=ink]
  \foreach \x/\name/\family in {1.05/{Uniform $U$}/0,3.38/{Alternating $A$}/1}{
    \begin{scope}[shift={(\x,0)}]
      \node[font=\rmfamily\bfseries\footnotesize] at (0,1.34) {\name};
      \draw[gridline] (0,0) circle[radius=.94cm];
      \foreach \i in {0,...,7}{
        \pgfmathsetmacro{\centerangle}{45*\i+22.5}
        \pgfmathsetmacro{\offsetangle}{11.25*(1-2*\family*mod(\i,2))}
        \draw[gridline] (0,0)--(45*\i:.94);
        \fill[ink] (\centerangle+\offsetangle:.81) circle[radius=1.55pt];
        \draw[slate,thick] (\centerangle-\offsetangle:.81) circle[radius=1.55pt];
      }
    \end{scope}
  }
  \fill[ink] (4.94,.75) circle[radius=1.6pt];
  \node[right] at (5.11,.75) {sign $s=+1$};
  \draw[slate,thick] (4.94,.29) circle[radius=1.6pt];
  \node[right] at (5.11,.29) {sign $s=-1$};
  \node[anchor=west,align=left,text=slate] at (4.83,-.50) {same pairs,\\different signs};
\end{tikzpicture}
\caption{\textbf{Two decoder tables for the same codes.} The eight sectors of pair two and the two angles that each table reconstructs, one per sign $s$ (filled $+1$, open $-1$). Every sector has the same two candidates in both tables. In the alternating table the sign order flips from sector to sector, so the pattern repeats every $90\dg$ instead of every $45\dg$. Schematic.}
\label{fig:geometry}
\end{figure}
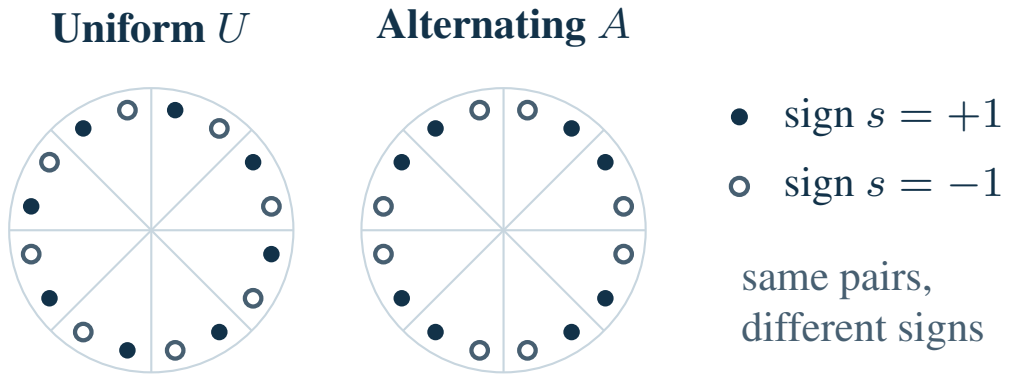

\paragraph{Same codes, different decoders.}
In a separate direct sweep, pair two (zero-based) uses three bits for radius and three for one of eight sectors. Other key coordinates use a fixed three-bit simulation. We keep the codes and group scales identical across decoders. For sector $i$ and sign $s\in\{-1,1\}$, we add to its center (Figure~\ref{fig:geometry})
\[
  U_s:\ s\pi/16,\qquad A_s:\ (-1)^i s\pi/16 .
\]
Each vector has exactly the same unordered pair of reconstructions under $U$ and $A$. Averaging squared error over signs therefore matches local distortion pointwise. Cross-token correlations can still change. An eighth-turn raises every sector index by one and leaves all radii, and so the group scale, unchanged. For a fixed sign the uniform decoder turns with it, so its response has period $\pi/4$ and only orders in $8\mathbb Z$ (Eq.~\eqref{eq:general-selection}). The offset of the alternating decoder changes sign under an eighth-turn and returns after a quarter-turn, so its response has period $\pi/2$ and admits angular order four.

We project the fixed readout error relative to same-origin FP32 at $\ell\omega_2$. Let $\Delta_\ell$ be the power at angular order $\ell$ averaged over the two $A$ signs minus power averaged over the two $U$ signs. The prediction is $\Delta_4>0$. For Section~\ref{sec:r1} we also take the power in half the difference between the curves for $s=1$ and $s=-1$, which removes what the two signs share. Both families admit angular order eight, so the theorem gives no direction there.

\subsection{H2. Moving and cancelling the harmonics}
\label{sec:h2}

\paragraph{Migration.}
We change only the rate of pair zero during M1 quantization, from one radian per position to $\omega' = 2\pi\cdot41/(4N)$. This changes $p=4N/(2\pi)\approx163$ to $p'=41$ in Eq.~\eqref{eq:window}. For harmonic $h$, we fold $hp$ and $hp'$ modulo $N$ into $[0,N/2]$ and round to the nearest bin. The six harmonics should move from bins $93,70,23,116,47,46$ to bins $41,82,123,92,51,10$ (Figure~\ref{fig:chain}C). With the new rate the signed orders giving the positive-frequency bins are $m_h=(1,2,3,-4,-5,-6)$. Using the same phase direction for all six would reverse half the predictions.

\begin{figure}[!ht]
\centering
\includegraphics[width=\linewidth]{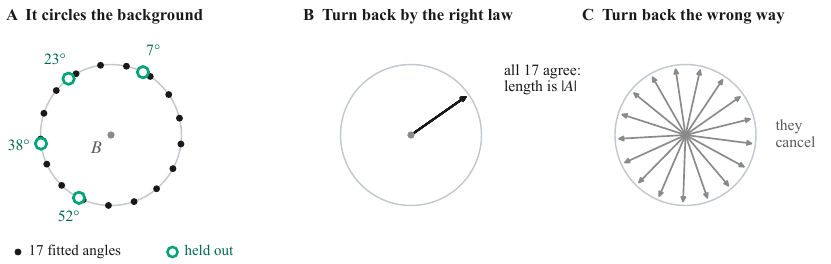}
\caption{\textbf{How the phase test works.} \textbf{A.} In the complex plane the coefficient of one bin circles the background $B$ as the start angle grows. The fit uses 17 angles (black) and predicts four new ones (green, held out); shown for the first harmonic. \textbf{B.} Turning each fitted point back by the predicted angle makes all 17 agree, and their mean is the amplitude $A$. \textbf{C.} Turning them the wrong way spreads them evenly, so their mean is zero. A wrong law therefore predicts no more than the background, which is an error of 100\% in Figure~\ref{fig:law}. Schematic.}
\label{fig:f-circle}
\end{figure}

\paragraph{Held-out phases.}
A start angle $\varphi$ added to pair zero turns the phase of order $m_h$ by $4m_h\varphi$ (Figure~\ref{fig:phase}; orders four to six turn clockwise because their signed orders are negative). At destination $k_h$, let $Z(\varphi)=\sqrt2 H_{k_h}(\varphi)$. For each input and order we use angles $\varphi_j=j\pi/34$, $0\leq j<17$, and fit a constant background $B$ and one complex amplitude
\begin{align}
 B &= \tfrac1{17}\textstyle\sum_j Z(\varphi_j), \nonumber\\
 A &= \tfrac1{17}\textstyle\sum_j [Z(\varphi_j)-B]e^{-4\ii m_h\varphi_j},\nonumber\\
 \widehat Z(\varphi)&=B+A e^{4\ii m_h\varphi}.
 \label{eq:phase}
\end{align}
We predict $7\dg,23\dg,38\dg,52\dg$ on the same input. Controls use $B$ alone, the opposite sign, or one higher absolute order with the same sign. Both rotating controls refit their amplitude on the same angles. This tests the phase slope with calibrated amplitude (Figure~\ref{fig:f-circle}). The 17-point fit aliases angular indices that differ by multiples of 17.

\paragraph{Cancellation.}
An extra $45\dg$ multiplies angular order $4m$ by $(-1)^m$. We average the two \emph{curves} at $7\dg$ and $52\dg$ before taking power. Write $Z_+$ and $Z_-$ for the coefficients of their half-sum and half-difference. Within the odd or even destinations, we pool over orders and inputs to measure
\begin{equation}
 \eta=\frac{\sum |Z_+|^2}{\sum (|Z_+|^2+|Z_-|^2)} .
 \label{eq:retention}
\end{equation}
Odd destinations should lose power and even ones keep it. Other sources at the same bin survive the angular cancellation.

\paragraph{A prediction for difference curves.}
Set $X=f_{7\dg}-f_{0\dg}$ and $Y=f_{52\dg}-f_{45\dg}$. Since $128\omega' \equiv \pi/4\pmod{\pi/2}$, a separable response $G_n(\theta)=B(n)+G(\theta)$ predicts
\[
 Y(n)= X((n+128)\bmod 256).
\]
The subtraction removes the background $B(n)$. This stronger prediction is exact when the other pairs do not modulate $G$.

\subsection{Tests on difference curves (H1d, H2e, H2f)}
\label{sec:differences}

These tests remove the part of the output that does not depend on the angle of pair zero. Write $f_\varphi$ for a sweep in which pair zero starts at $\varphi$, and $D=f_{0\dg}-f_{45\dg}$. For a separable response $B(n)+G(\theta)$ the background $B$ cancels and $D(n)=G(\theta_n)-G(\theta_n+45\dg)$, where $\theta_n$ is the angle reached at origin $n$. $D$ depends on $\theta_n$ modulo $90\dg$ only.

\paragraph{H1d.} At the native rate, eleven origins turn pair zero by $11$ radians, $630.25\dg$, which is a right angle up to $0.25\dg$ and full turns. With matched axes $D(n+11)\approx D(n)$. For unequal axes we take the difference between the sweeps with $2{+}4$ and $4{+}2$ bits, or $7{+}9$ and $9{+}7$. A quarter-turn exchanges the two (Eq.~\eqref{eq:exchange}), so this difference changes sign. We correlate each curve with itself eleven origins later.

\paragraph{H2e.} We order the slow curve $D$ by angle modulo $90\dg$, interpolate it linearly and read it at the angles $n$ of the native sweep. We correlate the result with the native curve $D$, input by input. The control reads the slow curve at the rate $1+2\pi\cdot8/(4N)$, which moves the first harmonic by eight bins. No parameter is fitted.

\paragraph{H2f.} We repeat the cancellation test of Appendix~\ref{sec:h2} after subtracting the background $B$ of Eq.~\eqref{eq:phase} from the half-sum $Z_+$.

\subsection{H3. Switching the signal off}
\label{sec:switch}

\begin{figure}[!ht]
\centering
\includegraphics[width=\linewidth]{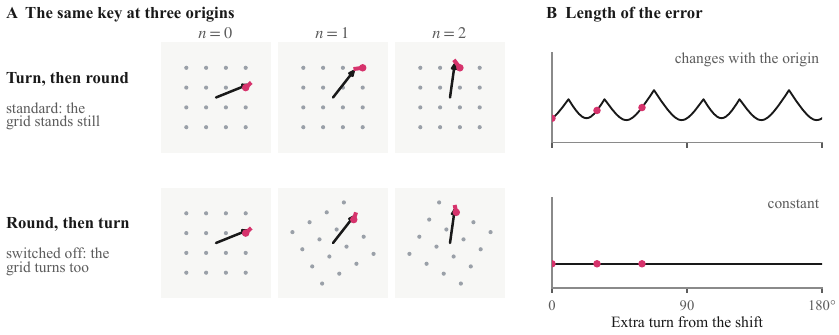}
\caption{\textbf{A grid that turns with the key switches the signal off.} \textbf{A.} One key at three origins; red is the rounding error. In the standard cache the key turns and the grid does not, so the error changes. If the key is rounded first, the grid turns with it and the error keeps its size and its direction relative to the key. \textbf{B.} The length of the error over half a turn. If the grid turns too, it is constant, not zero. Schematic with 2 bits per axis and one radian replaced by $30\dg$ per shift.}
\label{fig:f-frame}
\end{figure}

For a token at index $t$ in a group starting at $t_0$, let $u_t$ be its pre-RoPE key. Store $Q(u_t)$ (\emph{pre}) or $Q(R_{t-t_0}u_t)$ (\emph{block}). At read time apply $R_{t+n}$ or $R_{t_0+n}$, respectively. 
\begin{proposition}[Frame invariance]\label{prop:frame}
Let the rotary frequencies be fixed, let compression groups be defined by token index, and let the network depend on absolute position only through dot products of rotated queries and keys. With pre or block encoding and any fixed deterministic quantizer $Q$, every output at origin $n$ equals the output at origin zero in exact arithmetic.
\end{proposition}
\begin{proof}
Induct over layers. Suppose the vectors entering a layer agree at the two origins. Then so do $u_t$ and $R_{t-t_0}u_t$, and hence the stored values. The key used at read time is $R_{t+n}Q(u_t)=R_nR_tQ(u_t)$ for pre and $R_{t_0+n}Q(R_{t-t_0}u_t)=R_nR_{t_0}Q(R_{t-t_0}u_t)$ for block, which is $R_n$ times its value at origin zero. Uncompressed keys and all queries carry the same factor. Since $R_n$ is orthogonal, every attention score is unchanged, and so is the output of the layer.
\end{proof}
The proof uses no symmetry of $Q$. Only the dependence on the origin is gone: the stored error $Q(u)-u$ is still there (Figure~\ref{fig:f-frame}).

Define $e_a(n)=f_a(n)-f_{\fp}(n)$ using the same origin for both terms. The test compares $\V_n e_a$ between each turning grid and post. A cache can remove the origin dependence and still keep a fixed error, so we report agreement with FP32 as well. Table~\ref{tab:agreement} gives both. The three caches store the same number of bytes.

\section{Can the network create higher orders?}
\label{sec:mechanism}

\textbf{Yes.} Symmetry fixes which orders are allowed. It does not say where in the network they arise. An output harmonic need not be present in the key error. To test this on Qwen3-0.6B-Base and 1.7B-Base \citep{qwen3}, we froze the first 145 token states and replayed the last token in double precision. For the first key pair in every layer and key head, we sampled the reconstructed error at 32 angles per quarter-turn. We injected only its first harmonic, the sine and cosine terms at angular order four, into the uncompressed prefix keys. We removed the mean and every higher term. Other pairs and values were left uncompressed. This experiment is separate from the six-model test.

The largest injected amplitude ratio for harmonic orders two through six relative to the first was $1.2\times10^{-15}$. Yet both the second and third harmonics were detectable in the final fixed logit difference in all 80 paired conditions. These comprise 32 inputs at 0.6B and a subset of eight at 1.7B, each tested at both widths. Median second-harmonic amplitudes at 0.6B were $0.00710$ logit at K2 and $0.0000918$ at K4. Appendix~\ref{app:numerics} gives the numerical checks.

An affine map of a pure sinusoid could only pass through its frequency and add a constant. Higher orders here demonstrate nonlinear generation downstream of the injection. The key error of a real cache also contains higher orders of its own, so both routes can contribute to an output peak.

\section{Proof details and measurement conventions}
\label{app:counter}

\subsection{A one-step counterexample}

Take a two-dimensional head with frequency one. At origin zero a group of 32 rotated keys consists of $K_1=(0,0)$, $K_2=(1,0)$, and 30 copies of $(0,1)$. Choose the rotated query $q=(1,0)$. These vectors are attainable since the individual position rotations are invertible. A two-bit min--max grid on each axis represents all keys exactly.

At origin one let $c=\cos(1)$ and $s=\sin(1)$. The horizontal range becomes $[-s,c]$ and the vertical range $[0,s]$. The first key's unrounded horizontal code is $3s/(s+c)$, strictly between $3/2$ and $2$. Its reconstruction is $((2c-s)/3,0)$ in the shifted frame. The second key is exact at $(c,s)$. The shifted query is $(c,s)$, hence
\[
 \log\frac{\alpha_1(1)}{\alpha_2(1)}-\log\frac{\alpha_1(0)}{\alpha_2(0)}
 =\frac{c(2c-s)}{3\sqrt 2}>0 .
\]
Values $1,-\exp(-1/\sqrt 2),0,\ldots,0$ yield a scalar attention output of zero at origin zero and a positive output at origin one. A linear readout can pass the difference through. This establishes possibility for an integer shift even with adaptive ranges and fixed groups.

\subsection{Reflection, ties and approximate symmetry}
\label{app:grid}

Let $v_-$ and $v_+$ be the smallest and largest entry of $v$, $L_b=2^b-1$ and $\Delta=(v_+-v_-)/L_b$. Away from ties and for $v_+>v_-$, the code of $v_i$ is the nearest integer to $(v_i-v_-)/\Delta$. Reflecting the group changes the range to $[-v_+,-v_-]$, preserves the step and replaces the unrounded index $z$ by $L_b-z$. Unique nearest codes sum to $L_b$. Reconstruction therefore commutes with reflection. Constant groups can be reconstructed exactly. At half-integers, ties-to-even need not commute with reflection because $L_b$ is odd. Clamping a very small step and rounding a scale can create further deviations.

The angular checks of H1a also bound spectral content. Let $E_2/V$ be the share of angular energy at orders congruent to 2 modulo 4 for a response $x$ on the 128-point circle. Parseval's identity gives $E_2/V=\rho_{32}^2(x,x)/4-\rho_{64}^2(x,x)/8$, with $\rho$ as defined in Appendix~\ref{app:design}. The thresholds of H1a therefore keep this share below $10^{-4}$ for matched axes and force it above $0.00245$ for unequal axes.

\subsection{Spectrum and phase}
\label{app:numerics}

For each item we subtract the mean over origins, divide the DFT by $N$ and multiply interior positive-frequency coefficients by $\sqrt2$, keeping the Nyquist coefficient unscaled. Summed one-sided power then equals the population variance along the trace. Powers are averaged across items after taking squared moduli. At a frequency $\nu$ between bins we use $2|N^{-1}\sum_n (f(n)-\bar f)e^{-\ii\nu n}|^2$. The positive-frequency location at rate $\omega$ is the nearest integer to $\min(r,N-r)$ with $r=(4h\omega N/(2\pi))\bmod N$. At the original rate the unrounded harmonic is folded separately for each $h$.

For the phase fit, $\sum_j e^{4\ii m_h\varphi_j}=0$ since $m_h$ is nonzero modulo 17. This makes the columns of the complex least-squares fit orthogonal, giving Eq.~\eqref{eq:phase}. For the check in Appendix~\ref{sec:window}, $y'$ is the centered native curve after subtracting order zero and $\widehat y'$ the centered sum of the other orders at the native rate, and we report the explained variance $\mathrm{EV}=1-\|y'-\widehat y'\|^2/\|y'\|^2$ per input. The wrong-rate control adds $2\pi\cdot8/(4N)$ to $\omega_0$. No native trace is used for alignment or fitting.

\paragraph{Injection controls.}
A detected order must exceed $10^{-9}$ logit in one-sided amplitude and 100 times the zero-injection amplitude. Repeating the scan half an angular sample later must reproduce the phase-corrected complex coefficient to within 1\% relative error. This measures numerical repeatability.

\section{Extended related work}
\label{app:related}

\paragraph{Precision and position.}
\citet{bf16} show that BF16 arithmetic compromises the relative-position property of RoPE. \citet{scaling} study how rotation phase interacts with the quantization grid. \citet{shah2026local} trace position-dependent rounding error in logits to persistent key channel offsets. Particularly close to our starting point, \citet{aligned} observe that a quarter-turn of a rotary pair merely swaps its two channel labels when deriving RoPE-aligned query/key rotations. We use that exchange to predict angular orders of a final logit contrast and to test that exchanging the two axes gives the same curve a quarter-turn later. Chunk-phase effects in \citet{zhu2026weakspots} motivate a different control here. We preserve every token's slot within its compression group.

\paragraph{Representing the cache.}
KIVI motivates grouping keys along time \citep{liu2024kivi}. KVQuant already quantizes keys before RoPE \citep{hooper2024kvquant}. In our terms its grid turns with the keys, so the signal is off. Dual-QK undoes the rotation at a fixed bucket anchor before a dual transform and two-bit storage \citep{dualqk}. Its coordinates are close to our block encoding. It uses them to keep positions within the calibration window. PolarQuant uses polar coordinates \citep{wu2025polarquant}, and CommVQ develops commutative codebooks \citep{li2025commvq}. SpinQuant and RotateKV use rotations to improve quantization \citep{spin,rotate}. OptR optimizes a downstream output criterion \citep{optr}, while Block-GTQ allocates rate across rotary blocks \citep{blockgtq}. CarrierKV shows that a key component shared across tokens, once rotated by RoPE, enlarges the block scale of a low-bit cache, and subtracts it before the rotation \citep{carrierkv}. That is a second route by which position enters the quantization error. In looped language models, \citet{loopedkv} forecast the KL caused by cache quantization from a first-order propagation of the stored error; our forecast (Section~\ref{sec:forecast}) also uses a first-order propagation, applied to the position origin. Multiplying a gradient by a change in activations is also the standard first-order estimate in attribution patching \citep{syed}. What we add is one table per rotary pair, built from its period, and the ranking of origins for a fixed input. Our probe asks which parts of the error vary under a shared position shift.

\paragraph{Symmetry and spectra.}
Group equivariance provides the broader framework for asking which transformations survive an implementation \citep{cohen}. In vision, small input shifts and downsampling have exposed failures of translation invariance \citep{azulay,zhang}. In sequence models, FoPE studies how linear layers and activations damage the frequency spectrum of positional representations \citep{fope}, and SpectrumQuant transforms the key cache along the token dimension \citep{wang2026spectrumquant}. Our Fourier axis indexes repeated evaluations of a fixed text. This lets us change a quantizer's angle without changing what the model reads.

\section{Design and checks of the six-model test}
\label{app:design}

\paragraph{Population.}
We use Llama-3.2-1B and 3B \citep{llama3}, Qwen2.5-Math-1.5B \citep{qwen25math}, Qwen3-4B \citep{qwen3}, OLMo-2-1124-7B \citep{olmo2} and DeepSeek-LLM-7B-Base \citep{deepseekllm}. The first four use grouped-query attention and the last two use multi-head attention (Table~\ref{tab:models}).

\begin{table}[!ht]
\centering
\caption{\textbf{The six models.} The rate $\omega_j$ of pair $j$ is the RoPE base to the power $-j$ over the number of pairs per head, so pair zero turns by one radian per position in every model. The two Llama models also slow down their slower pairs, from pair 15 (1B) and pair 29 (3B) on.}
\label{tab:models}
\small
\begin{tabular}{@{}lcccrc@{}}
\toprule
Model & Layers & Query / key heads & Pairs per head & RoPE base & $\omega_1$\\
\midrule
Llama-3.2-1B & 16 & 32 / 8 & 32 & 500{,}000 & 0.664\\
Qwen2.5-Math-1.5B & 28 & 12 / 2 & 64 & 10{,}000 & 0.866\\
Llama-3.2-3B & 28 & 24 / 8 & 64 & 500{,}000 & 0.815\\
Qwen3-4B & 36 & 32 / 8 & 64 & 1{,}000{,}000 & 0.806\\
OLMo-2-1124-7B & 32 & 32 / 32 & 64 & 500{,}000 & 0.815\\
DeepSeek-LLM-7B-Base & 30 & 32 / 32 & 64 & 10{,}000 & 0.866\\
\bottomrule
\end{tabular}
\end{table}

Each model sees the same 512 source items. We generate 64 forward and 64 reverse retrieval items. We draw 128 items each from WikiText-103 training articles \citep{merity2016pointer}, Python source from 16 PyPI projects, and GSM8K training material \citep{cobbe2021verifiers}. We froze the intersection accepted by all six tokenizers before collection; it kept all 512 items. Token boundaries may differ across models. Every input supplies 128 prefix tokens, 18 suffix tokens and one target. The domain changes the input form while the output tests remain fixed.

\paragraph{Unit of inference.}
The 256 origins of an item form a single curve. We resample items in pairs across conditions, stratifying retrieval by direction, with 10,000 bootstrap replicates. We use pointwise 95\% percentile intervals. Each model and domain is reported separately. The widths are separate. These are repeated measurements on shared items.

\paragraph{What each check requires.}
Table~\ref{tab:rules} lists the rules.

\begin{table}[!ht]
\centering
\caption{\textbf{When a check passes.} ``Each'' counts the checks per model and domain, at all widths; the total sums them over the 24 model--domain combinations. CI denotes a paired interval for a mean. Appendix~\ref{app:measure} defines $\Delta_4$ and $\eta$.}
\label{tab:rules}
\small
\setlength{\tabcolsep}{4pt}
\begin{tabular}{@{}cccl@{\hspace{6pt}}r@{}}
\toprule
Pred. & Test & Each & Required evidence & Total\\
\midrule
1 & H0  &3& CI above zero for $\V_n f_{\post}-\V_n f_{\fp}$. & 72\\
2 & H1a &8& Per set of grids: three matches within 2\%, one mismatch above 10\%. & 192\\
  & H1b &4& Each unequal grid exceeds the matched one in mean power at $2\omega_0$. & 96\\
  & H1c &1& CI above zero for $\Delta_4$ at pair two. & 24\\
  & H1d &5& CI for the correlation above zero (matched) or below zero (unequal). & 120\\
3 & H2a &3& CIs above zero for both losses and both gains, orders one and two. & 72\\
  & H2b &18& Each order: lower held-out error than all three controls. & 432\\
  & H2c &3& Raw $\eta_{\rm odd}<\eta_{\rm even}$. & 72\\
  & H2d &3& Shift 128 alone minimizes the pooled squared error. & 72\\
  & H2e &3& CIs above zero for the correlation and for its lead over the wrong rate. & 72\\
  & H2f &3& Background removed: $\eta_{\rm even}-\eta_{\rm odd}>0.2$. & 72\\
4 & H3 &6& CI below zero for the change in error variance, each turning grid. & 144\\
\bottomrule
\end{tabular}
\end{table}

For H1a define $\rho_s(x,y)$ as the root of the ratio of summed within-item mean squared differences between $x(n)$ and $y(n+s)$ to summed within-item variance of $x$. With circular indexing, we require
\begin{align*}
 \rho_{32}(33,33)&<0.02,&\rho_{32}(24,42)&<0.02,\\
 \rho_{64}(24,24)&<0.02,&\rho_{32}(24,24)&>0.10 .
\end{align*}
Here $24$ abbreviates $2+4$ bits. With eight-bit keys the same four conditions use $8+8$, $7+9$ and $9+7$ bits. These checks use the isolated angular scan. H1b instead uses a native-rate M1 sweep. H1c uses the matched-code M2 experiment. H1a and H1b do not use K2 or K4, so they count once for each set of grids.

For H2a, orders one and two enter the joint criterion; Figure~\ref{fig:hits} shows all six. For H2b, we average the squared modulus of complex error over four held-out angles and then over inputs. H2c uses the raw half-sum, keeping the background. A tie fails the strict pooled test.

H0 compares the variances of two readouts. H3 measures the variance of their paired error curves relative to a common FP32 reference. These quantities differ when the reference itself changes. Table~\ref{tab:rules} keeps the two estimands separate. A check on an interval passes only if the whole interval lies on the predicted side of zero.

\paragraph{Distances on single inputs.}
Table~\ref{tab:gaps} computes every quantity on single inputs and reports the median and the quartiles over all 3{,}072 model--input pairs. For H1a the quantities are the three $\rho_s$ that must vanish, with the sums taken over one input. For H2b it is the angle between the predicted and the measured complex coefficient after subtracting the fitted background, for each of the four new start angles and six orders. For H2e it is the correlation of the two difference curves, for H2f the share of power with the background removed, and for H3 the error variance of a turning grid divided by that of the fixed grid, for each of the two turning grids. Where an input gives several values, all of them enter the median.

\paragraph{Eight-bit keys.}
K8 repeats the tests on the same models, inputs, origins and readout, except H1c, whose polar codes do not depend on the width of the keys. The error is small enough for rounding ties to matter, so in M1 we rotate and round pair zero in double precision; everything else stays in FP32. In M2 the keys take the values that the packed format returns, integer codes with an FP16 minimum and step per group. K8 sweeps at the start angle $45\dg$ and the native rate, and the same sweeps at K4 and K2, complete the difference curves of Appendix~\ref{sec:differences}.

\paragraph{Agreement of the two measurements.}
The controlled rotation and the direct renumbering agree at K4 and K2. Renumbering every token reproduced the migration outcomes group for group, and simulated curves from the two paths matched with mean $\mathrm{EV}$ between 0.998 and 1.000 in all 48 groups. Reusing an origin-zero packed cache tracked the true post-rotation curve equally well, with every interval for $\mathrm{EV}$ above 0.99. Two alternative readouts, the fixed top-two contrast and the margin against a re-selected rival, gave the same outcomes, apart from H2d at K2, where 20 and 18 of 24 groups passed instead of 21.

\begin{table}[t]
\centering
\caption{\textbf{Origin dependence and agreement with full precision.} Means over the 24 model--domain combinations. Keys are rounded after the rotation (post), before it (pre) or relative to their group (block), with eight (K8), four (K4) or two (K2) bits. ``Changed'' is the share of items whose top token at some origin differs from its own top token at origin zero. ``Disagree'' and the Kullback--Leibler divergence (KL) compare each origin with FP32 at the same origin.}
\label{tab:agreement}
\footnotesize
\begin{tabular}{@{}llrrr@{}}
\toprule
Width & Cache & Changed & Disagree $\downarrow$ & KL $\downarrow$\\
\midrule
K8 & post  & 0.39\% & 0.11\% & $1.4\times10^{-5}$\\
   & pre   & 0      & 0.13\% & $1.3\times10^{-5}$\\
   & block & 0      & 0.13\% & $1.3\times10^{-5}$\\
\midrule
K4 & post  & 6.38\% & 1.78\% & 0.0042\\
   & pre   & 0      & 1.37\% & 0.0036\\
   & block & 0      & 1.99\% & 0.0043\\
\midrule
K2 & post  & 30.27\% & 10.66\% & 0.137\\
   & pre   & 0.13\%  & 8.85\%  & 0.120\\
   & block & 0.03\%  & 11.06\% & 0.138\\
\bottomrule
\end{tabular}
\end{table}

\paragraph{Forecast.} For each model and item we ran one FP32 forward and backward pass at origin zero and took the gradient of the fixed top-two contrast with respect to all post-rotation prefix keys. For each input and rotary pair we tabulated $A_j$ of Eq.~\eqref{eq:pair-table} at 128 angles on $[0,\pi/2)$ with the packed quantizer of each width, interpolated each table by its Fourier series of orders $4m$, read it at $n\omega_j$ and summed over pairs (Eq.~\eqref{eq:forecast}) to obtain $\hat f(n)$ for origins 1--255. No gain, offset or phase was fitted. For each model--item combination, the 64 origins with the lowest $\hat f$ form the sensitive group and the 64 with the highest the stable group. The controls use the unsigned key error at each origin, or a full-circle table whose Fourier series uses every order.

\begin{table}[t]
\centering
\caption{\textbf{Forecast of sensitive origins.} A flip is a top token at origin $n$ that differs from FP32 at the same origin. Varying combinations flip at some but not all scored origins. Flip rates average all 3{,}072 combinations, and AUCs average the varying ones. The unsigned control ranks origins by the size of the key error; the full-circle control uses the same gradient without the quarter-turn symmetry. Intervals resample items.}
\label{tab:forecast}
\footnotesize
\begin{tabular}{@{}lrr@{}}
\toprule
 & K4 & K2\\
\midrule
Varying combinations & 196 & 900\\
Sensitive minus stable flip rate (pp) $\uparrow$ & 2.53 [2.07, 3.02] & 7.34 [6.59, 8.13]\\
Models with a positive estimate $\uparrow$ & 6/6 & 6/6\\
Without Llama-3.2-1B (pp) $\uparrow$ & 1.84 [1.42, 2.30] & 6.79 [6.00, 7.62]\\
Mean AUC, forecast $\uparrow$ & 0.941 & 0.761\\
Mean AUC, unsigned control & 0.512 & 0.498\\
Forecast minus unsigned $\uparrow$ & 0.429 [0.408, 0.450] & 0.263 [0.248, 0.279]\\
Mean AUC, full-circle control & 0.882 & 0.748\\
Forecast minus full-circle $\uparrow$ & 0.059 [0.051, 0.068] & 0.014 [0.011, 0.017]\\
\bottomrule
\end{tabular}
\end{table}

\section{Reproducibility}
\label{app:repro}

\paragraph{Inputs and checks.}
The test uses a fixed list of 512 source records. The sample size of 128 per domain was chosen to estimate within-group direction rates and large paired effects.

\paragraph{Execution.}
Validation runs use FP32, eager attention, TF32 disabled, seed 621430 and 4 to 64 origins per batch. For each item we bind its input hash, target, fixed reference and model snapshot. Native uncompressed split and shift checks require maximum absolute logit discrepancies below 0.01. For bootstrap resampling, the retrieval seed is 621433 and the other domains use 621434. We preserve the 64+64 retrieval split. Intervals are pointwise and reflect input variation within each domain. The records store every curve, so all statistics can be recomputed without running a model; doing so gives the same outcome for every check.

\paragraph{Readouts.}
The two alternative readouts of Appendix~\ref{app:design} are the difference between the top two FP32 logits and the gap to the current best alternative. Full-vocabulary KL uses natural logs.

\section{Six-model results by model}
\label{app:models}

Tables~\ref{tab:models-a} and~\ref{tab:models-b} give one row per model for the tests of Sections~\ref{sec:validation} and~\ref{sec:forecast}, averaged over the four domains, at K4 and K2; AUC averages over inputs, as in Figure~\ref{fig:application}. Table~\ref{tab:k8} does the same for eight-bit keys.

\begin{table}[!ht]
\centering\small\setlength{\tabcolsep}{3pt}
\caption{\textbf{Results by model, part A: phenomenon, symmetry and migration.} One row per model, 512 inputs each, mean over the four domains. Two numbers separated by a slash are K4 / K2. \emph{Changed}: inputs whose post-RoPE top-1 token differs from its own origin-zero choice at one or more origins (\%). \emph{H1a}: domains meeting all four angular checks; largest relative difference among the three pairs that should coincide (threshold $<2\%$); smallest difference for the pair that should not (threshold $>10\%$). \emph{H1b}: power at $2\omega_0$ relative to $3{+}3$ bits, for $2{+}4$ / $4{+}2$ (mean of per-domain ratios). \emph{H1c}: inputs on which the alternating decoder carries more power than the uniform one at $4\omega_2$ and $12\omega_2$, which only it admits, and at $8\omega_2$, which both admit. \emph{H2a}: inputs with both first-order shifts (\%), and checks passed out of 8 (4 domains $\times$ 2 widths); the remaining cell, whose interval includes zero, is named in parentheses.}
\label{tab:models-a}
\resizebox{\linewidth}{!}{%
\begin{tabular}{l c c c c c c c c c l}
\toprule
 & H0 & \multicolumn{3}{c}{H1a symmetry} & H1b & \multicolumn{3}{c}{H1c decoder (\%)} & \multicolumn{2}{c}{H2a migration} \\
\cmidrule(lr){3-5}\cmidrule(lr){7-9}\cmidrule(lr){10-11}
Model & Changed (\%) & Pass $\uparrow$ & Same (\%) $\downarrow$ & Differ (\%) $\uparrow$ & $2\omega_0$ gain ($\times$) $\uparrow$ & $4\omega_2$ $\uparrow$ & $12\omega_2$ $\uparrow$ & $8\omega_2$ & Order 1 (\%) $\uparrow$ & Passed $\uparrow$ \\
\midrule
Llama-3.2-1B & 15 / 67 & 4/4 & 1.39 & 133 & 101 / 102 & 100 & 99 & 17 & 83 / 93 & 8/8 \\
Qwen2.5-Math-1.5B & 6 / 32 & 4/4 & 0.63 & 142 & 76 / 73 & 100 & 98 & 24 & 73 / 90 & 8/8 \\
Llama-3.2-3B & 10 / 41 & 4/4 & 0.04 & 133 & 110 / 107 & 100 & 95 & 14 & 84 / 95 & 8/8 \\
Qwen3-4B & 2 / 9 & 4/4 & 0.30 & 142 & 150 / 149 & 99 & 97 & 25 & 83 / 94 & 8/8 \\
OLMo-2-7B & 2 / 8 & 4/4 & 0.62 & 135 & 63 / 62 & 99 & 98 & 13 & 66 / 87 & 7/8 (retr. K4) \\
DeepSeek-7B & 4 / 25 & 4/4 & 0.04 & 125 & 65 / 63 & 100 & 97 & 20 & 86 / 91 & 8/8 \\
\bottomrule
\end{tabular}}
\end{table}

\begin{table}[!ht]
\centering\small\setlength{\tabcolsep}{3pt}
\caption{\textbf{Results by model, part B: phase, cancellation, trace, switch and forecast.} Mean over the four domains. \emph{H2b}: largest held-out error of the predicted law over the six orders, relative to the constant model (\%, K4 / K2). \emph{H2c}: retention after averaging $7^\circ$ and $52^\circ$ (K4, raw), odd and even orders (\%). \emph{H2d}: checks passed out of 8; the remaining cell is named in parentheses. \emph{H3}: how many times smaller the error variance across origins is under pre and block (average of the two factors) than under post. \emph{Sensitive origins}: AUC of the forecast and of the unsigned control (K4, \%, mean over inputs; Section~\ref{sec:forecast}). \emph{All}: checks passed per model (740 of 744 at K4, K2 and with three-bit grids).}
\label{tab:models-b}
\resizebox{\linewidth}{!}{%
\begin{tabular}{l c c c l c c c c}
\toprule
 & H2b phase & \multicolumn{2}{c}{H2c retention (\%)} & H2d trace & H3 switch & \multicolumn{2}{c}{Sensitive origins, AUC (\%)} & All \\
\cmidrule(lr){3-4}\cmidrule(lr){7-8}
Model & Max error (\%) $\downarrow$ & Odd ${\to}\,0$ & Even ${\to}\,100$ & Passed $\uparrow$ & Variance cut ($\times$) $\uparrow$ & Forecast $\uparrow$ & Control & H0--H3 $\uparrow$ \\
\midrule
Llama-3.2-1B & 1.1 / 28.0 & 14 & 100 & 8/8 & 10,886 / 143,417 & 94 & 52 & 124/124 \\
Qwen2.5-Math-1.5B & 0.5 / 7.6 & 27 & 100 & 8/8 & 29,084 / 86,877 & 94 & 51 & 124/124 \\
Llama-3.2-3B & 3.3 / 21.2 & 25 & 99 & 8/8 & 11,330 / 53,934 & 95 & 49 & 124/124 \\
Qwen3-4B & 2.8 / 11.4 & 15 & 100 & 7/8 (math K2) & 12,990 / 53,007 & 95 & 54 & 123/124 \\
OLMo-2-7B & 4.3 / 18.7 & 38 & 98 & 7/8 (retr. K2) & 7,248 / 64,311 & 87 & 62 & 122/124 \\
DeepSeek-7B & 1.0 / 17.9 & 15 & 100 & 7/8 (retr. K2) & 21,342 / 48,743 & 97 & 46 & 123/124 \\
\bottomrule
\end{tabular}}
\end{table}

\begin{table}[!ht]
\centering
\caption{\textbf{Eight-bit keys, model by model.} Averages over the four domains. \emph{Answer changes}: inputs whose next token depends on the origin; it is zero for every model once the grid turns with the keys. \emph{Error variance} over the origins in logit$^2$, with a fixed grid and with a grid that turns (the larger of our two versions). \emph{H1a}: largest difference between curves that must coincide / smallest between curves that need not. \emph{H2b}: error of the phase law relative to a model without phase, averaged over six orders. \emph{H1d}: correlation of the difference curve with itself a right angle later, for $8{+}8$ / unequal ($7{+}9$ minus $9{+}7$) bits. \emph{H2e}: correlation of the curve predicted from the slow sweep with the measured one. \emph{H2f}: power kept after averaging two angles and removing the background, odd / even orders.}
\label{tab:k8}
\small\setlength{\tabcolsep}{4pt}
\resizebox{\linewidth}{!}{%
\begin{tabular}{@{}lcccccccc@{}}
\toprule
 & Answer & \multicolumn{2}{c}{Error variance} & H1a (\%) & H2b & H1d & H2e & H2f (\%)\\
\cmidrule(lr){3-4}
Model & changes (\%) & grid fixed & grid turns ${\to}\,0$ & ${\to}\,0$ / large & (\%) $\downarrow$ & ${\to}\,1$ / ${\to}\,{-}1$ & ${\to}\,1$ & odd ${\to}\,0$ / even ${\to}\,100$\\
\midrule
Llama-3.2-1B & 1.0 & $7.5\!\times\!10^{-5}$ & $7.9\!\times\!10^{-7}$ & 0.1 / 137 & 7.3 & 0.54 / $-0.75$ & 0.86 & 0.9 / 100.0\\
Qwen2.5-Math-1.5B & 0.8 & $3.8\!\times\!10^{-4}$ & $3.2\!\times\!10^{-7}$ & 0.2 / 137 & 10.8 & 0.47 / $-0.69$ & 0.83 & 1.3 / 100.0\\
Llama-3.2-3B & 0.0 & $3.8\!\times\!10^{-5}$ & $1.2\!\times\!10^{-7}$ & 0.2 / 135 & 7.0 & 0.52 / $-0.74$ & 0.86 & 0.7 / 100.0\\
Qwen3-4B & 0.0 & $1.5\!\times\!10^{-4}$ & $4.1\!\times\!10^{-7}$ & 0.4 / 134 & 12.0 & 0.47 / $-0.69$ & 0.83 & 1.8 / 99.9\\
OLMo-2-7B & 0.0 & $5.2\!\times\!10^{-5}$ & $2.5\!\times\!10^{-7}$ & 0.2 / 132 & 27.5 & 0.34 / $-0.59$ & 0.77 & 7.0 / 96.3\\
DeepSeek-7B & 0.6 & $8.9\!\times\!10^{-5}$ & $1.1\!\times\!10^{-7}$ & 0.2 / 136 & 9.2 & 0.52 / $-0.75$ & 0.85 & 1.0 / 100.0\\
\midrule
All & 0.4 & $1.3\!\times\!10^{-4}$ & $3.0\!\times\!10^{-7}$ & 0.4 / 132 & 12.3 & 0.48 / $-0.70$ & 0.83 & 2.1 / 99.4\\
\bottomrule
\end{tabular}}
\end{table}

\begin{figure}[!ht]
\centering
\includegraphics[width=\linewidth]{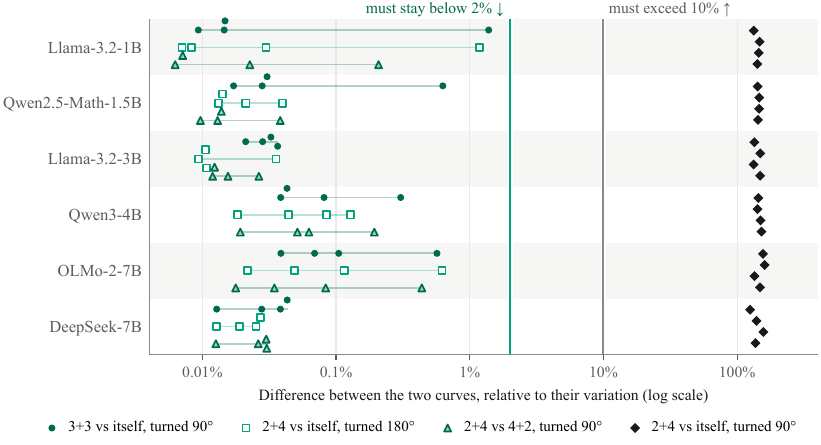}
\caption{\textbf{Symmetry decides which curves coincide.} Pair zero alone turns through a full circle, which gives one output curve per grid; $3{+}3$, $2{+}4$ and $4{+}2$ are the bits on its two axes. We compare the curve of one grid with a rotated copy of the same or the swapped grid (H1a). Each mark is one model and domain (128 inputs). The three green comparisons are required to agree by Eq.~\eqref{eq:exchange}, with a limit of 2\%. The black comparison breaks the symmetry and had to exceed 10\%. Marks that would touch are moved off their line; only the horizontal position carries data.}
\label{fig:symmetry}
\end{figure}

\begin{figure}[!ht]
\centering
\includegraphics[width=.62\linewidth]{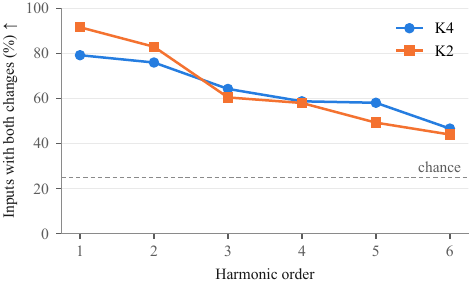}
\caption{\textbf{The move on single inputs.} Share of inputs on which slowing pair zero lowered the power in the old bin of a harmonic and raised it in the new one (H2a), mean over six models and four domains. Harmonic order $m$ completes $4m$ cycles per full turn of the pair. K4 and K2: four- and two-bit keys. The dashed line is the 25\% expected if both directions were independent coin flips.}
\label{fig:hits}
\end{figure}

\begin{figure}[!ht]
\centering
\includegraphics[width=\linewidth]{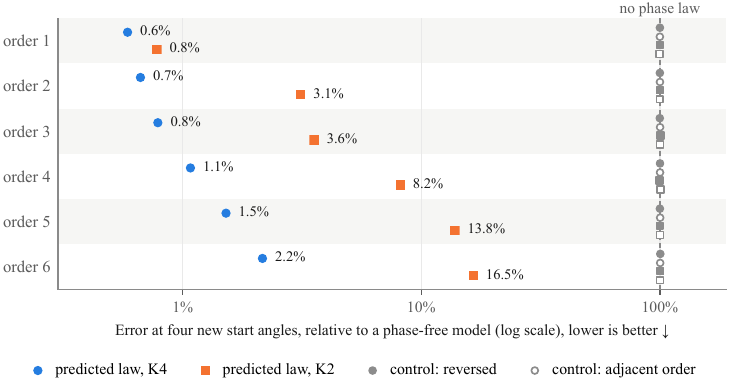}
\caption{\textbf{The start angle sets the phase, as computed.} The background and amplitude of each input are fitted on 17 start angles, and the law $4m\varphi$ then predicts four new ones (H2b). Squared error relative to a model without phase, mean over six models and four domains. Harmonic order $m$ completes $4m$ cycles per full turn of the pair. K4 and K2: four- and two-bit keys. The two controls refit their amplitude but turn the wrong way or use the adjacent order.}
\label{fig:law}
\end{figure}

\begin{figure}[!ht]
\centering
\includegraphics[width=\linewidth]{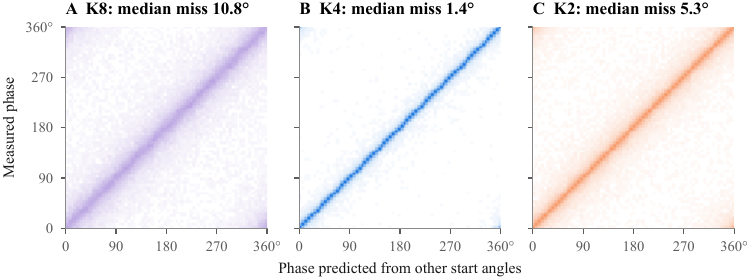}
\caption{\textbf{The measured phase follows the predicted one on single inputs.} The background and amplitude of each input are fitted on 17 start angles, and the law $4m\varphi$ predicts the phase at four new ones (H2b). Each panel holds 73{,}728 phases: 3{,}072 model--input pairs, four new angles and six harmonic orders. Color gives the share of each column, on the same scale in all panels; a perfect prediction lies on the diagonal. The corners at the upper left and lower right are close to it as well, because $0\dg$ and $360\dg$ are the same phase. K8, K4 and K2: eight-, four- and two-bit keys.}
\label{fig:phases}
\end{figure}

\begin{figure}[!ht]
\centering
\includegraphics[width=\linewidth]{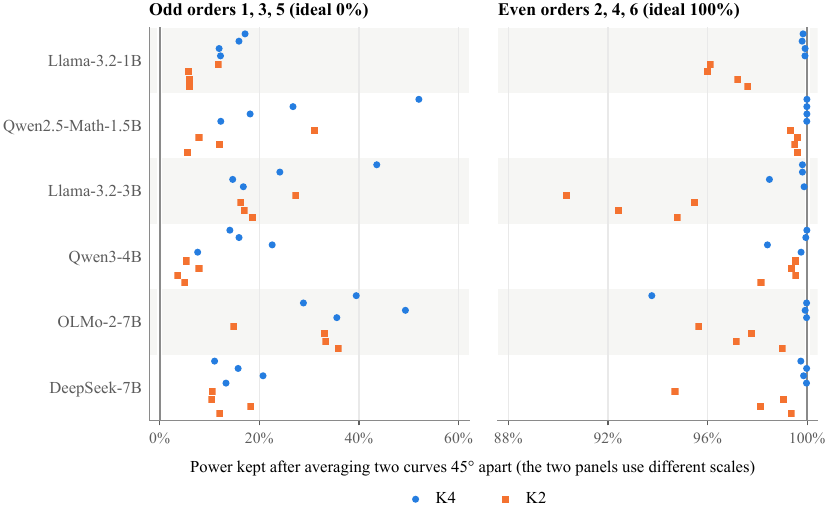}
\caption{\textbf{Averaging two start angles removes most power at the odd-order bins.} Share of power kept at the predicted bins after averaging the curves at $7\dg$ and $52\dg$ (H2c). Harmonic order $m$ completes $4m$ cycles per full turn of the pair. K4 and K2: four- and two-bit keys. The gray lines mark the ideal values, 0\% for odd and 100\% for even orders. The four marks of each color are the four domains, from top to bottom retrieval, prose, code and mathematics. Other pairs that contribute to the same bins can leave power at the odd orders.}
\label{fig:parity}
\end{figure}

\begin{figure}[!ht]
\centering
\includegraphics[width=\linewidth]{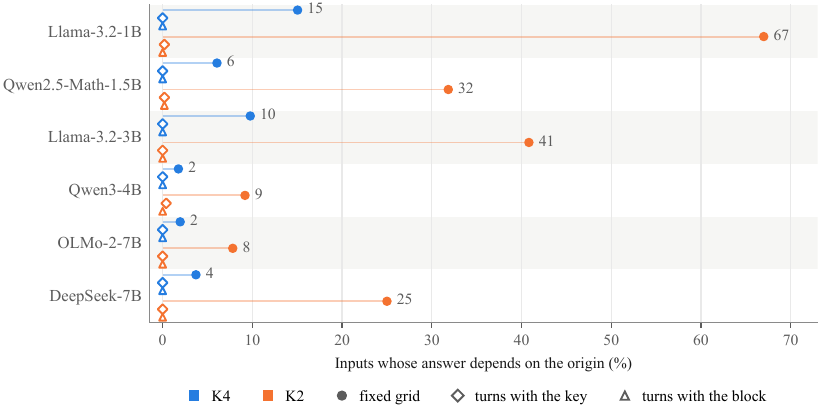}
\caption{\textbf{Switching the signal off.} Share of inputs whose top token at some origin differs from the one at origin zero. Six models, 512 inputs each, positions renumbered by 0 to 255. Color gives the width: four-bit (K4) or two-bit (K2) keys. Filled circles: the grid is fixed while the keys turn (post-RoPE quantization), and 2--15\% of inputs respond at K4 and 8--67\% at K2. Open marks: the grid turns with each key (pre) or with each block of 32 consecutive keys (block), and the response is zero or nearly so. In full precision it is zero for every model.}
\label{fig:stability}
\end{figure}

\begin{figure}[!ht]
\centering
\includegraphics[width=\linewidth]{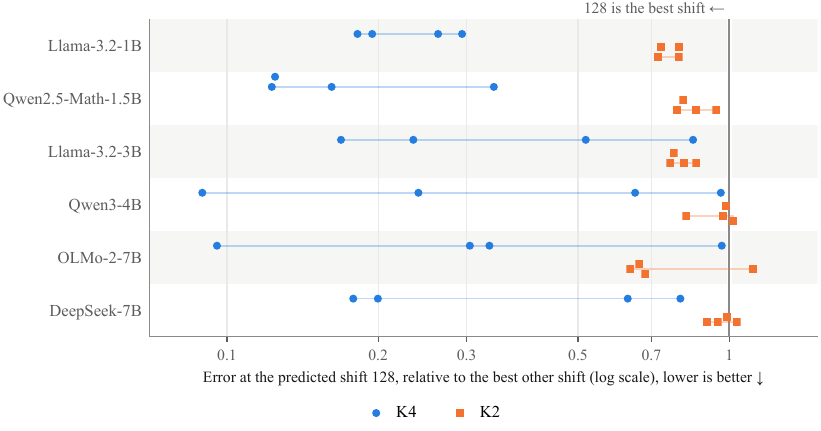}
\caption{\textbf{The predicted shift between difference curves.} Write $f_\varphi$ for the output over the 256 origins when pair zero starts at angle $\varphi$. The curve $f_{52\dg}-f_{45\dg}$ should equal $f_{7\dg}-f_{0\dg}$ shifted by 128 origins (H2d). For each model and domain we divide the squared error at shift 128 by the smallest error at any other shift, so a value below one means that 128 fits best. This holds in 45 of 48 groups, and in the other three, at K2, the error at 128 is within 12\% of the smallest. K4 and K2: four- and two-bit keys. Marks that would touch are moved off their line; only the horizontal position carries data.}
\label{fig:shift}
\end{figure}

Figures~\ref{fig:symmetry}--\ref{fig:shift} show one test each: which curves coincide (H1a), how often the move appears on single inputs (H2a), the phase at new angles (H2b, Figures~\ref{fig:law} and~\ref{fig:phases}), the cancellation of odd orders (H2c), the switch (H0 and H3) and the shift between difference curves (H2d).

The checks that did not pass are listed here. In test H2a, one group is OLMo-2-1124-7B on retrieval at K4. Its order-one means moved in the predicted directions, with about 100 of 128 inputs agreeing and intervals that include zero. The other 24 are all groups at K8, where at least one interval includes zero (Section~\ref{sec:widths}). In test H1b, OLMo-2-1124-7B on retrieval with $7+9$ bits has 0.95 times the mean power of $8+8$ bits.

Figure~\ref{fig:shift} shows test H2d at K4 and K2 for every model and domain; at K8 all 24 groups pass. At shift 128 the squared error of the median group is 2.5\% of its typical value over all shifts at K4 (0.7--56\% across groups) and 25\% at K2 (10--70\%). In three K2 groups another shift has a slightly smaller error: 178 for Qwen3-4B on mathematics (by 1.7\%) and DeepSeek-LLM-7B-Base on retrieval (3.5\%), and 28 for OLMo-2-1124-7B on retrieval (11.6\%). These shifts are nearly equivalent in phase: they differ from 128 by 50 and 100 origins, over which the first harmonic turns by $8.008$ and $16.016$ cycles.

\end{document}